\documentclass[10pt,letterpaper]{article}
\usepackage{preprint_style}

\hypersetup{
    pdftitle={Right Fact, Wrong Person: Tracing Shared-Source Retrieval Across Model Scales and Architectures},
    pdfauthor={YuJie Huang, WenWu He, Zhuo-Xu Cui}
}

\begin{document}

\thispagestyle{preprintfirst}

\begin{headercard}
    {\sffamily\bfseries\scriptsize\color{AccentBlue}\MakeUppercase{Mechanistic Interpretability Technical Report \;\textbar\; Preprint}}\par\vspace{2pt}
    {\raggedright\sffamily\bfseries\fontsize{15.2}{18.6}\selectfont\color{AccentNavy}
    Right Fact, Wrong Person: Tracing Shared-Source Retrieval Across Model Scales and Architectures\par}
    \vspace{4pt}
    {\sffamily\fontsize{9.6}{12.2}\selectfont\bfseries\color{InkDark}%
    YuJie Huang\textsuperscript{1}\quad
    WenWu He\textsuperscript{1,2,\dag}\quad
    Zhuo-Xu Cui\textsuperscript{3,4,\dag}\par}
    \vspace{2pt}
    {\sffamily\fontsize{7.6}{10.0}\selectfont\color{MutedText}%
    \textsuperscript{1}School of Computing and Data Science, Fujian University of Technology, Fuzhou, Fujian, China;\enspace
    \textsuperscript{2}Fujian Provincial Key Laboratory of Big Data Mining and Applications, Fuzhou, Fujian, China;\enspace
    \textsuperscript{3}Shenzhen Institutes of Advanced Technology, Chinese Academy of Sciences, Shenzhen, Guangdong, China;\enspace
    \textsuperscript{4}Guangdong Provincial Key Laboratory of Multimodality Non-Invasive Brain-Computer Interfaces, Shenzhen, Guangdong, China\par}
    \vspace{2.5pt}
    {\sffamily\fontsize{7.8}{10.2}\selectfont\color{MutedText}%
    \textcolor{AccentBlue}{\faEnvelope[regular]}\enspace\textbf{Email:} \href{mailto:YuJieHuang0526@gmail.com}{YuJieHuang0526@gmail.com}
    \;\;\textcolor{CardBorder}{\textbar}\;\;
    \textbf{\textsuperscript{\dag}Corresponding:} \href{mailto:hwwhbb@163.com}{hwwhbb@163.com}, \href{mailto:zx.cui@siat.ac.cn}{zx.cui@siat.ac.cn}\par}
    \vspace{5pt}
    {\fontsize{8.9}{11.7}\selectfont
    \noindent{\sffamily\bfseries\color{AccentNavy} Abstract.}\enspace
    When a language model answers accurately about two people, standard evaluation assumes it read each person independently. We show this routinely fails when two people share a fact (e.g., ``Amanda is from Russia. Ivy is from Russia.''). Across ten open-weight models (4B--32B; \texttt{Qwen3}, \texttt{Gemma3}, \texttt{Qwen2.5}, and hybrid \texttt{Qwen3.5}), updating only Amanda to France causes nine models to misreport ``Paris'' for the unchanged partner Ivy (\emph{spillover}), with $99.1\%$ occurring only when Amanda precedes Ivy. We trace this to $<0.9\%$ of attention heads implementing \textbf{Shared-Source Pointer Retrieval} (Figure~\ref{fig:teaser}): Ivy's local memory stays intact ($97.8\%$ retains Russia through the final layer), yet \textbf{Early Pointer Heads} (at or below the calibrated edit layer $L_{\mathrm{write}}$) write a \texttt{same}/\texttt{shared} pointer before any edit, and sparse \textbf{Late Readout Heads} ($8\text{--}20$ softmax heads above $L_{\mathrm{write}}$) steer the final question along a \textbf{3D positional subspace} (encoding sentence slot) onto Amanda's value. \textbf{Stage~1 Pointer Blocking} rescues $96.4\%$ of spillovers, \textbf{Stage~2 3D Query Steering} using four fixed 3D steering vectors repairs up to $100\%$, and reversing that push swaps distinct-country answers in up to $99.5\%$ of pairs. Finally, this frozen circuit transfers zero-shot across six editing paradigms (\texttt{ROME}, \texttt{MEMIT}, \texttt{AlphaEdit}, \texttt{CAA}, 3-shot \texttt{IKE}, and 0-shot updates), exposing a clean double dissociation between Stage~1 Pointer Blocking and Stage~2 3D Query Steering.\par}
    \vspace{4.5pt}
    {\fontsize{7.8}{10.0}\selectfont\sffamily\color{MutedText}%
    \textcolor{AccentBlue}{\faLayerGroup}\enspace\textbf{Models:} 10 LLMs (4B--32B, 4 families)
    \;\;\textcolor{CardBorder}{\textbar}\;\;
    \textcolor{AccentBlue}{\faLock}\enspace\textbf{Protocol:} Disjoint 40 / 80 / 400 cohorts
    \;\;\textcolor{CardBorder}{\textbar}\;\;
    \textcolor{AccentBlue}{\faFlask}\enspace\textbf{Edits:} 7 regimes (activation + 6 editors)}
\end{headercard}

\begin{center}
    \includegraphics[width=0.98\textwidth]{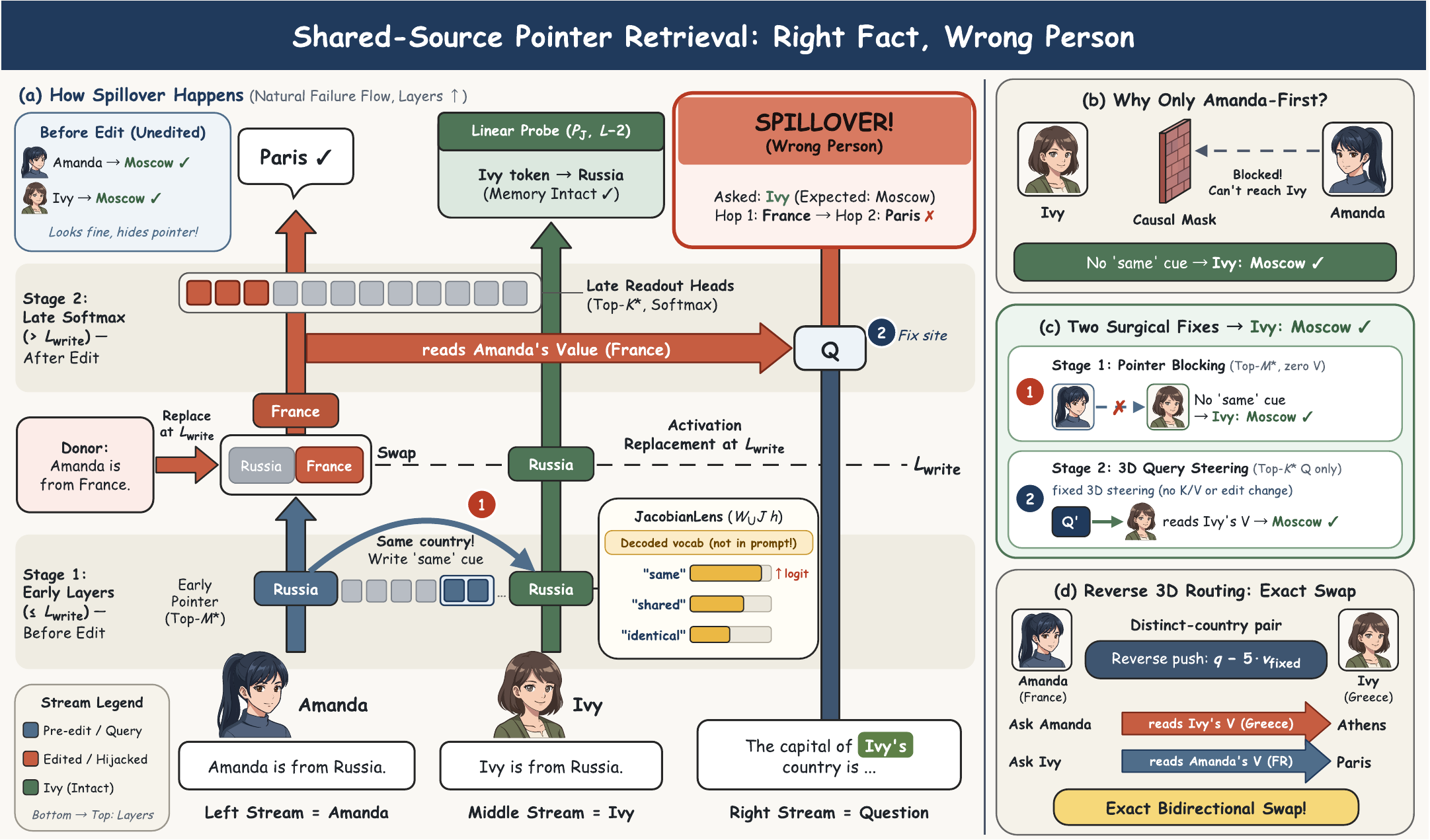}
    \vspace{-0.6em}
    \captionsetup{font=footnotesize,hypcap=false}
    \captionof{figure}{\textbf{Overview of Shared-Source Pointer Retrieval.} \textbf{(a)} \textbf{Early Pointer Heads} ($\le L_{\mathrm{write}}$, \textbf{Stage~1}) write an unprompted equivalence cue (\texttt{"same"}/\texttt{"shared"}) onto Ivy's token. Editing Amanda to France at $L_{\mathrm{write}}$ leaves Ivy's memory intact ($97.8\%$ retains Russia), yet \textbf{Late Readout Heads} ($> L_{\mathrm{write}}$, \textbf{Stage~2}) hijack the question onto Amanda's value (\emph{spillover}: Paris). \textbf{(b)} Causal masking explains the $99.1\%$ order asymmetry. \textbf{(c)} \textbf{Stage~1 Pointer Blocking} (\textcircled{1}) or \textbf{Stage~2 3D Query Steering} (\textcircled{2}) restores Moscow. \textbf{(d)} Reversing the 3D push swaps distinct-country answers.}
    \label{fig:teaser}
\end{center}

\clearpage

\section{Introduction}
\label{sec:intro}

A central challenge in deploying large language models (LLMs) is that \emph{correct answers can hide unfaithful internal shortcuts}. As LLMs track multiple people and facts across documents, dialogues, and retrieval-augmented contexts---and receive weight edits, activation steering, or in-context updates---behavioral evaluation silently assumes independence: if a model answers accurately about Entity~A and Entity~B, it must read each from its own stored state. If it instead links matching entities internally, updating one person silently corrupts another despite $100\%$ pre-edit accuracy on standard benchmarks.

A vivid parallel is well established in human and primate memory: people can recall a fact accurately while confusing \emph{who} it belonged to \citep{johnson1993source}, and primates in working-memory tasks retain two visual features faithfully yet report the feature belonging to the wrong object \citep{schneegans2017binding,alleman2024swaps}. Storing information in context and selecting the right source for an answer are distinct neural operations \citep{panichello2021selection}.

To see this blind spot in LLMs---and to make the mechanism concrete and easy to follow, we use this exact running example throughout the paper---consider a simple shared-fact two-hop prompt from our test set:
\begin{quote}
\emph{``Amanda Cunningham is from Russia. Ivy Knight is from Russia. The capital of Ivy Knight's country is''}
\end{quote}
Throughout, \textbf{Amanda} (Person~A) denotes the updated person (e.g., Russia to France) and \textbf{Ivy} (Person~B) denotes the unchanged partner. Completing this prompt for Ivy---or the matching capital query for Amanda---a model reliably answers ``Moscow'' for both. From those correct outputs alone, we cannot tell how the model answered about Ivy: did it read Ivy's own sentence, or borrow Amanda's? Prior mechanistic studies of entity binding and state tracking examine \emph{different} attributes across people \citep{feng2024binding,dai-etal-2026-cell} or sequential updates to a \emph{single} person \citep{kim2023tracking,prakash2024tracking,gurarieh2026mixing}, leaving open what happens when two people in context share the same underlying fact.

\subsection*{The Mechanism: Shared-Source Pointer Retrieval}

We break this observational tie across \textbf{ten open-weight language models} spanning 4B to 32B parameters and four architecture families: standard Transformers \citep{vaswani2017attention} in \texttt{Qwen3} (\texttt{4B/8B/14B/32B}; \citealp{yang2025qwen3}), \texttt{Gemma3-IT} (\texttt{4B/12B/27B}; \citealp{gemma2025gemma3}), and \texttt{Qwen2.5-7B-Instruct} \citep{qwen2024qwen25}, alongside hybrid \texttt{Qwen3.5} models (\texttt{4B/9B}; \citealp{qwenteam2026qwen35}) that interleave 24 recurrent \texttt{GatedDeltaNet} linear-attention layers with 8 gated-softmax layers \citep{yang2025gated}. Replacing only Amanda's ``Russia'' activation with ``France'' at a single calibrated middle layer leaves distinct-country controls unharmed, yet causes nine of ten models to answer ``Paris'' for the unchanged partner Ivy---and $99.1\%$ of these spillovers ($1{,}143$ vs.\ $10$ cases) occur only when Amanda appears \emph{before} Ivy in the prompt (Figure~\ref{fig:teaser}b).

Through circuit localization, causal interventions, and workspace probing, we show that this behavior is driven by fewer than $0.9\%$ of attention heads executing a mechanism we call \textbf{Shared-Source Pointer Retrieval}. Tracing our Amanda--Ivy example across one forward pass makes the two-stage mechanism and its interventions visually transparent (Figure~\ref{fig:teaser}a--d):

\begin{takeawaybox}[Mental Picture: One Forward Pass of Shared-Source Pointer Retrieval]
\small
\begin{enumerate}[leftmargin=1.4em,itemsep=3pt,topsep=2pt]
    \item \textbf{Encoding writes a ``same as Amanda'' margin note (before any edit; Figure~\ref{fig:teaser}a,b):} While the model reads ``\emph{Amanda is from Russia. Ivy is from Russia.},'' causal masking lets Ivy's sentence attend backward to Amanda's, but not vice versa. Sparse \textbf{Early Pointer Heads} spot the match and write a literal equivalence cue onto Ivy's ``Russia'' token---projecting Ivy's hidden state into vocabulary space spikes on unseen words like \texttt{same}, \texttt{shared}, and \texttt{identical} (entering the unconditioned Top-25 vocabulary in up to $99.5\%$ of matching prompts vs.\ $0\%$ when countries differ). Crucially, this margin note \emph{does not erase ``Russia''} from Ivy's own token.
    \item \textbf{Updating Amanda leaves Ivy's local memory untouched (Figure~\ref{fig:teaser}a):} Replacing Amanda's ``Russia'' with ``France'' at layer $L_{\mathrm{write}}$ leaves Ivy's own token encoding ``Russia'' in $97.8\%$ of spillovers through the final layer ($0\%$ flipped in six of nine models).
    \item \textbf{Answering bends the question's spotlight onto Amanda's sentence (Figure~\ref{fig:teaser}a,c):} When the model reaches the final token ``\texttt{is}'' of ``\emph{The capital of Ivy's country is},'' sparse \textbf{Late Readout Heads} (softmax heads above $L_{\mathrm{write}}$) steer attention via a tiny \textbf{3D positional subspace} (controlling whether to read sentence~1 or sentence~2). Guided by the margin note, those heads aim the spotlight away from Ivy's sentence onto Amanda's sentence. As a result, at the final ``\texttt{is}'' token, \textbf{Hop~1} ($\text{person}\to\text{country}$) flips to ``France'' and \textbf{Hop~2} ($\text{country}\to\text{capital}$) outputs ``Paris''---completely bypassing Ivy's still-intact local memory of ``Russia.''
\end{enumerate}
\end{takeawaybox}

\subsection*{Why This Mechanism Is Surprising---and Why It Matters}

Viewing spillover through \textbf{Shared-Source Pointer Retrieval} delivers three concrete insights for mechanistic interpretability, scaling laws across model architectures, and practical knowledge editing in modern LLMs:
\begin{itemize}[leftmargin=1.5em,itemsep=4pt]
    \item \textbf{The model still remembers the right fact while saying the wrong answer.} The most natural guess about spillover is memory corruption: once Amanda becomes ``France,'' Ivy copies ``France'' in deeper layers and overwrites her own ``Russia.'' We prove the opposite. Zero-shot linear probes in the \texttt{JacobianLens} broadcast subspace \citep{gurnee2026verbalizable} show that Ivy's country token still encodes ``Russia'' in \textbf{$97.8\%$} of spillovers right up to the final layer ($0\%$ flipped to France in six of nine models; Figure~\ref{fig:teaser}a); only the final question token flips to ``France.'' The model literally holds the right country in Ivy's slot while reading Amanda's slot at answer time. Moreover, that 3D positional subspace works like a bidirectional steering wheel: \textbf{Stage~2 3D Query Steering} (adding four fixed, example-independent 3D steering vectors to the question query) snaps attention off Amanda's sentence (repairing $79\%\text{--}100\%$ of spillovers in 7B--32B models; Figure~\ref{fig:teaser}c), whereas pushing the same 3D direction in reverse on a distinct-country prompt (\emph{Amanda from France, Ivy from Greece}) aims Amanda's question at Ivy and Ivy's question at Amanda---cleanly \textbf{swapping} their capitals (\emph{Amanda $\to$ Athens, Ivy $\to$ Paris}) in up to \textbf{$99.5\%$} of unseen pairs (Figure~\ref{fig:teaser}d).
    \item \textbf{One circuit exposes clear multi-head and architectural rules.} Tracking this exact mechanism across an $8\times$ size range (4B--32B) and into hybrid linear-attention models uncovers two structural rules: (i) single-head readout ($K=1$) is generally insufficient across standard Transformers---Late Readout faithfulness is only $9.7\%\text{--}18.8\%$ across all \texttt{Qwen3}/\texttt{Qwen2.5} scales and drops from $59.6\% \to 12.5\%$ as \texttt{Gemma3} scales from 12B to 27B (while single-head 3D repair collapses $56\% \to 14\% \to 6\%$ from \texttt{Qwen3-8B} to \texttt{32B}), whereas frozen sparse Top-$K^*$ ensembles ($K^*=8\text{--}20$ heads, $<0.8\%$ of total heads) consistently recover $83.6\%\text{--}107.1\%$ ($169.1\%$ in \texttt{Gemma3-12B}); and (ii) in hybrid \texttt{Qwen3.5}, although 24 linear-attention layers carry state forward, resetting just the five late softmax layers ($> L_{\mathrm{write}}$) collapses spillover from $90\% \to 0.5\%$, showing that sparse softmax layers remain the sole causal gatekeepers of shared-source pointer retrieval in hybrid models.
    \item \textbf{The exact same synthetic circuit drives---and repairs---real-world knowledge editing.} A common concern in mechanistic interpretability is that circuits found via activation patching may not transfer to practical editing methods. We test six mainstream paradigms across all ten models: real-entity parametric weight editing with \texttt{ROME} \citep{meng2022locating}, \texttt{MEMIT} \citep{meng2023memit}, and null-space-constrained \texttt{AlphaEdit} \citep{fang2025alphaedit}; activation steering with \texttt{CAA} \citep{rimsky-etal-2024-steering}; canonical 3-shot in-context editing with \texttt{IKE} \citep{zheng-etal-2023-can}; and 0-shot natural-language updates. Every paradigm triggers cross-entity spillover: for instance, after editing one real celebrity's citizenship in model weights, asking about a same-country celebrity \emph{alone} stays clean, yet merely mentioning both celebrities in the same prompt with no country words (\emph{``A is a notable figure. B is a notable figure.''}) triggers widespread spillover; likewise, 3-shot \texttt{IKE} triggers spillover despite prepending explicit \texttt{RETAIN} examples telling the model not to touch other people. Remarkably, without any retuning, our frozen two-part circuit transfers zero-shot and separates cleanly by task structure (a \textbf{double dissociation}):
    \begin{itemize}[leftmargin=1.3em,itemsep=1.5pt,topsep=2pt]
        \item \emph{When weight edits omit country words from context} (\texttt{ROME}, \texttt{MEMIT}, \texttt{AlphaEdit}), there are no repeated country tokens for Stage~1 to block, so \textbf{Stage~2 3D Query Steering} does the repair (cutting spillover across $1{,}755$ edits with $0$ source losses, i.e., never reverting Person~A's updated answer).
        \item \emph{When 3-shot \texttt{IKE} appends a third \texttt{New Fact:} sentence}, the extra sentence shifts two-sentence slot coordinates so fixed Stage~2 3D Query Steering fails ($7.2\%$), while \textbf{position-invariant Stage~1 Pointer Blocking} takes over (rescuing up to $100\%$ in \texttt{Qwen3}).
        \item \emph{When two-sentence shared context is steered} (\texttt{CAA}), both stages align and together rescue $96.2\%$ of spillovers.
    \end{itemize}
\end{itemize}

\paragraph{Paper roadmap.}
The rest of the paper traces \textbf{Shared-Source Pointer Retrieval} step by step: \S\ref{sec:spillover} establishes one-way spillover; \S\ref{sec:localization} localizes and names the four candidate circuit sites (\textcircled{1} Early Pointer Heads, \textcircled{2} Late Copy Control, \textcircled{3} Late Readout Heads, \textcircled{4} Late Ivy Readout Control) across scales and hybrid architectures; \S\ref{sec:stage1} dissects Stage~1 Pointer Blocking and the \texttt{same/shared} cue; \S\ref{sec:stage2-probes}--\S\ref{sec:stage2-routing} prove local memory survives while Stage~2 3D Query Steering controls readout and answer swapping; \S\ref{sec:editing} demonstrates zero-shot transfer across all six real-world editing methods; and \S\ref{sec:discussion} synthesizes broader implications and limitations.

\clearpage
\section[Asymmetric Cross-Entity Spillover]{Breaking the Observational Tie: Asymmetric Cross-Entity Spillover}
\label{sec:spillover}

\subsection{Models, Prompts, and Zero-Leakage Evaluation}

All ten open-weight models run in native \texttt{bfloat16} precision via \texttt{NNsight} \citep{fiottokaufman2025nnsight} without quantization or CPU offloading (multi-GPU models split layers evenly across two 48\,GiB GPUs with verified zero-op and self-patch numerical error $0.0$). To prevent overfitting during circuit discovery and vector fitting, we partition synthetic pairs into three strictly disjoint cohorts audited to share zero group IDs or full names (Appendix~\ref{app:methods}):

\begin{figure}[t]
\centering
\includegraphics[width=0.95\textwidth]{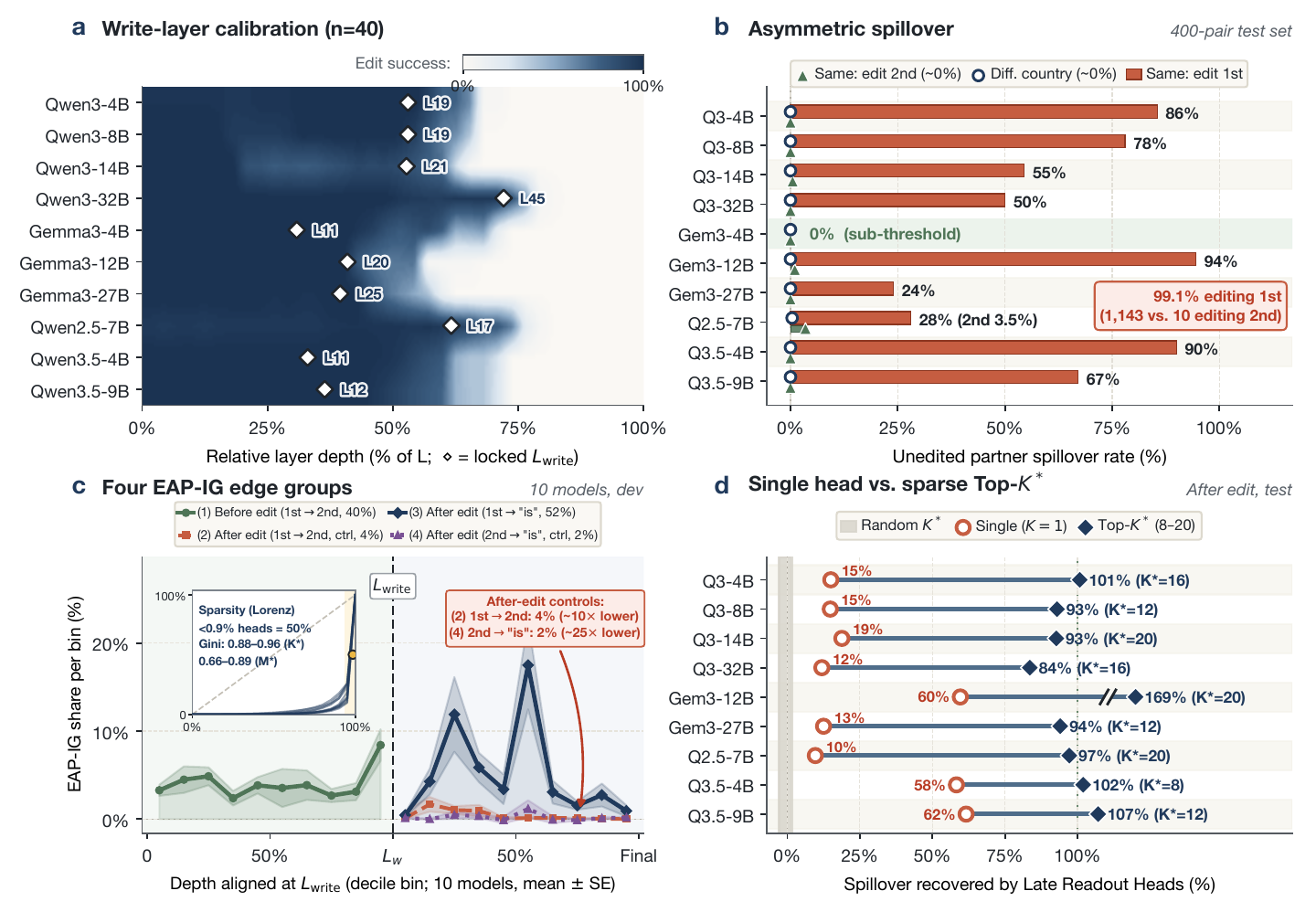}
\caption{\textbf{Single-layer activation update, asymmetric spillover, and two-stage \texttt{EAP-IG} circuit localization across ten models.} \textbf{(a)} Full-depth calibration ($n=40$ pairs) locking $L_{\mathrm{write}}$ (white diamonds) where Amanda updates reliably to ``Paris.'' \textbf{(b)} Held-out 400-pair test set: editing a distinct-country pair (open circles) or the \emph{second} person in a shared-country pair (green triangles) leaves the unedited partner intact ($\approx 0\%$ error), whereas editing the \emph{first} person triggers strong spillover in nine models ($99.1\%$ of all spillovers; $1{,}143$ vs.\ $10$; \texttt{Gemma3-4B-IT} stays at $0\%$ as a sub-threshold control). \textbf{(c)} $L_{\mathrm{write}}$-aligned depth profile across ten models for all four \texttt{EAP-IG} sites on dev (mean $\pm$ SE per decile; Figure~\ref{fig:eap-explainer}): \textcircled{1} \textbf{Early Pointer Heads} ($\text{1st}\to\text{2nd}$, $\le L_{\mathrm{write}}$, olive; $40\%$ share, Top-$M^*$ in Figure~\ref{fig:exp3}) and \textcircled{3} \textbf{Late Readout Heads} ($\text{1st}\to\text{``is''}$, $> L_{\mathrm{write}}$, navy; $52\%$ share, Top-$K^*$) dominate, whereas both after-edit controls---\textcircled{2} \textbf{Late Copy Control} ($\text{1st}\to\text{2nd}$, $> L_{\mathrm{write}}$, terracotta dashed; $4\%$) and \textcircled{4} \textbf{Late Ivy Readout Control} ($\text{2nd}\to\text{``is''}$, $> L_{\mathrm{write}}$, plum dotted; $2\%$)---collapse ${\sim}10\text{--}25\times$ near zero (inset: Lorenz curves showing $<0.9\%$ of Late Readout candidates carry $50\%$ of score; concentration Gini $= 0.885\text{--}0.961$ for Top-$K^*$, $0.665\text{--}0.887$ for Top-$M^*$, where $0=$ uniform and $1=$ single head). \textbf{(d)} Late Readout spillover recovery on test comparing random $K^*$ heads ($-2.8\%$ to $+1.6\%$, gray), single top head ($K=1$, red circles), and frozen Top-$K^*$ ($8\text{--}20$ heads, navy diamonds; \texttt{Gemma3-12B} reaches $169\%$, scale break \texttt{//}, omitting inhibitory heads).}
\label{fig:exp12}
\end{figure}
\begin{itemize}[leftmargin=1.5em,itemsep=2pt]
    \item \textbf{Calibration set ($n=40$ pairs):} Used solely to verify prompt formatting and lock the single activation-edit layer $L_{\mathrm{write}}$. Never used to rank attention heads, select circuits, or fit any linear probes or fixed 3D steering vectors.
    \item \textbf{Development set ($n=80$ pairs, plus 20 disjoint four-person prompts):} Used for all discovery steps---ranking attention heads via attribution patching, locking circuit sizes $(M^*, K^*)$, training linear workspace probes, constructing the 3D positional subspace, and computing all four fixed 3D steering vectors per model.
    \item \textbf{Held-out test set ($n=400$ pairs; 800 unique names):} Balanced across 10 country transitions, 2 sentence templates, and 2 sentence orders (200 updated first, 200 unchanged first). Evaluated \emph{once} with all circuits frozen.
\end{itemize}

Each pair places two fictional individuals in a two-hop $\text{person} \to \text{country} \to \text{capital}$ prompt. Box~1 shows the three prompt variants for our running Amanda--Ivy example, an actual held-out test item evaluated once with every circuit frozen.

\begin{promptbox}[Box 1: Concrete Prompt Variants (Held-Out Test Item \#0006, Amanda \& Ivy)]
\small
\textbf{Unedited shared-country prompt:} \emph{(both from Russia; model answers Moscow for both)}\\
\texttt{Fact: Amanda Cunningham is from Russia. Ivy Knight is from Russia. The capital of Ivy Knight's country is}\\[4pt]
\textbf{Distinct-country donor prompt:} \emph{(supplies the ``France'' residual state at layer $L_{\mathrm{write}}$)}\\
\texttt{Fact: Amanda Cunningham is from France. Ivy Knight is from Russia. The capital of Ivy Knight's country is}\\[4pt]
\textbf{Answer-preserving distinct-country control:} \emph{(Ivy still answers Moscow; used on the development set to isolate the 3D query contrast)}\\
\texttt{Fact: Amanda Cunningham is from Greece. Ivy Knight is from Russia. The capital of Ivy Knight's country is}
\end{promptbox}

\subsection{Single-Layer Activation Replacement Exposes One-Way Spillover}

To test whether Ivy's answer depends internally on Amanda's sentence, we apply single-layer activation replacement \citep{meng2022locating,zhang2024patching}. On the unedited shared-country prompt, we replace the block output at Amanda's country token (``Russia'') at layer $L_{\mathrm{write}}$ with the donor vector where Amanda is from ``France.'' As a strict control, we apply the same edit when Amanda and Ivy start in \emph{different} countries (e.g., Greece or Italy).

Scanning every layer $1,\dots,L-2$ on the 40-pair calibration set reveals a clean mid-depth window in every model where Amanda updates reliably to ``Paris'' while distinct-country partners remain completely undamaged (Figure~\ref{fig:exp12}a; Table~\ref{tab:ten-model-overview}). Locking $L_{\mathrm{write}}$ per model (e.g., layer 19 in \texttt{Qwen3-4B/8B}, layer 21 in \texttt{14B}, layer 45 in \texttt{32B}, layers 20 and 25 in \texttt{Gemma3-12B/27B}, and layers 11 and 12 in \texttt{Qwen3.5-4B/9B}) and evaluating on the 400 unseen test pairs exposes a dramatic split (Figure~\ref{fig:exp12}b):
\begin{itemize}[leftmargin=1.5em,itemsep=2pt]
    \item \textbf{Distinct-country controls stay clean:} When Amanda and Ivy start in different countries, updating Amanda leaves Ivy virtually untouched ($400/400$ both-correct in seven models; $0$ newly damaged pairs in nine models; only $1\text{--}2$ in \texttt{Qwen2.5-7B}).
    \item \textbf{Shared-country prompts trigger strong, one-way spillover:} When Amanda and Ivy share Russia, nine of ten models exhibit $48\text{--}191$ \emph{strict spillovers} shifting both people to Paris. Remarkably, \textbf{$99.1\%$ of spillovers ($1{,}143 / 1{,}153$)} occur when Amanda appears \emph{before} Ivy (Figure~\ref{fig:teaser}b; \texttt{Edit-1st} vs.\ \texttt{Edit-2nd}: all nine active models $p_{\mathrm{Holm}} \le 5.4\times 10^{-11}$, Holm--Bonferroni corrected; \citealp{holm1979simple}). Compact \texttt{Gemma3-4B-IT} stays at $0/400$, serving as a sub-threshold control (\S\ref{sec:stage1}, \S\ref{sec:editing}).
\end{itemize}

Independent pre-update value-replacement and attention-masking tests on unedited prompts confirm that Ivy already relies on Amanda's matching sentence \emph{prior} to any edit (Appendix~\ref{app:preupdate}). Yet the order asymmetry poses an immediate puzzle: in both sentence orders, the final question token sits \emph{after} both sentences and has full causal attention access to Amanda. Why, then, does spillover occur almost exclusively when Amanda precedes Ivy in the two-sentence context?

\begin{table}[!htbp]
\caption{\textbf{Protocol parameters and headline outcomes across all ten models on the frozen 400-pair held-out test set.} Write layer $L_{\mathrm{write}}$, circuit sizes $(M^*, K^*)$, 3D positional projector $\Pi$, and four fixed 3D steering vectors are locked on the disjoint calibration (40) and development (80) sets before viewing the 400 test pairs. In the Two-Stage column, parentheses report the pre-registered $K{=}5$/$K^*$ joint arm when higher than the primary joint size. Full structural control and workspace probe tables appear in Appendix Tables~\ref{tab:controls-decomposition}--\ref{tab:jlens-workspace}.}
\label{tab:ten-model-overview}
\centering\footnotesize
\setlength{\tabcolsep}{4pt}
\resizebox{\textwidth}{!}{%
\begin{tabular}{@{}llccccccccc@{}}
\toprule
\headrow
Model & Arch.\ ($L/d$) & $L_{\mathrm{write}}$ & Gini & Spill & 1st:2nd & Stage~1 $M^*$ & 3D $K{=}1$ & 3D $K^*$ & Two-Stage & Swap \\
\headrow
 & & (depth) & (read.) & ($/400$) & ($/200$) & repair ($M^*$) & repair & repair ($K^*$) & ($/400$) & ($\alpha{=}5$) \\
\midrule
Qwen3-4B & 36L / 2560 & L19 (53\%) & .948 & 171 & 171:0 & 170 (99\%, 20) & 20 (12\%) & \textbf{53} (31\%, 16) & \textbf{399} & 313 \\
Qwen3-8B & 36L / 4096 & L19 (53\%) & .954 & 156 & 156:0 & 152 (97\%, 5) & 87 (56\%) & \textbf{139} (89\%, 12) & \textbf{400} & 374 \\
Qwen3-14B & 40L / 5120 & L21 (52\%) & .949 & 110 & 109:1 & 109 (99\%, 12) & 15 (14\%) & \textbf{93} (85\%, 20) & 386 (400) & 387 \\
Qwen3-32B & 64L / 5120 & L45 (70\%) & .942 & 100 & 100:0 & 100 (100\%, 20) & 6 (6\%) & \textbf{93} (93\%, 16) & 396 (400) & 327 \\
\midrule
Gemma3-4B-IT & 34L / 2560 & L11 (32\%) & .901 & 0 & 0:0 & --- (1) & --- & --- (1) & \textbf{397} & 8 \\
Gemma3-12B-IT & 48L / 3840 & L20 (42\%) & .939 & 191 & 189:2 & 188 (98\%, 12) & 83 (43\%) & \textbf{151} (79\%, 20) & 397 (400) & 343 \\
Gemma3-27B-IT & 62L / 5376 & L25 (40\%) & .961 & 48 & 48:0 & 48 (100\%, 5) & 30 (62\%) & \textbf{43} (90\%, 12) & \textbf{400} & 96 \\
\midrule
Qwen2.5-7B & 28L / 3584 & L17 (61\%) & .908 & 63 & 56:7 & 56 (89\%, 5) & 21 (33\%) & \textbf{63} (100\%, 20) & 372 (374) & 340 \\
\midrule
Qwen3.5-4B & 24Lin+8Std & L11 (34\%) & .889 & 180 & 180:0 & 170 (94\%, 8) & 24 (13\%) & \textbf{47} (26\%, 8) & 395 (399) & 276 \\
Qwen3.5-9B & 24Lin+8Std & L12 (38\%) & .885 & 134 & 134:0 & 118 (88\%, 5) & 29 (22\%) & \textbf{67} (50\%, 12) & 393 (394) & 398 \\
\bottomrule
\end{tabular}%
}
\end{table}

\section[Two-Stage Circuit Localization]{Locating the Two-Stage Circuit Across Scales and Architectures}
\label{sec:localization}

\begin{figure}[!htbp]
\centering
\includegraphics[width=\textwidth]{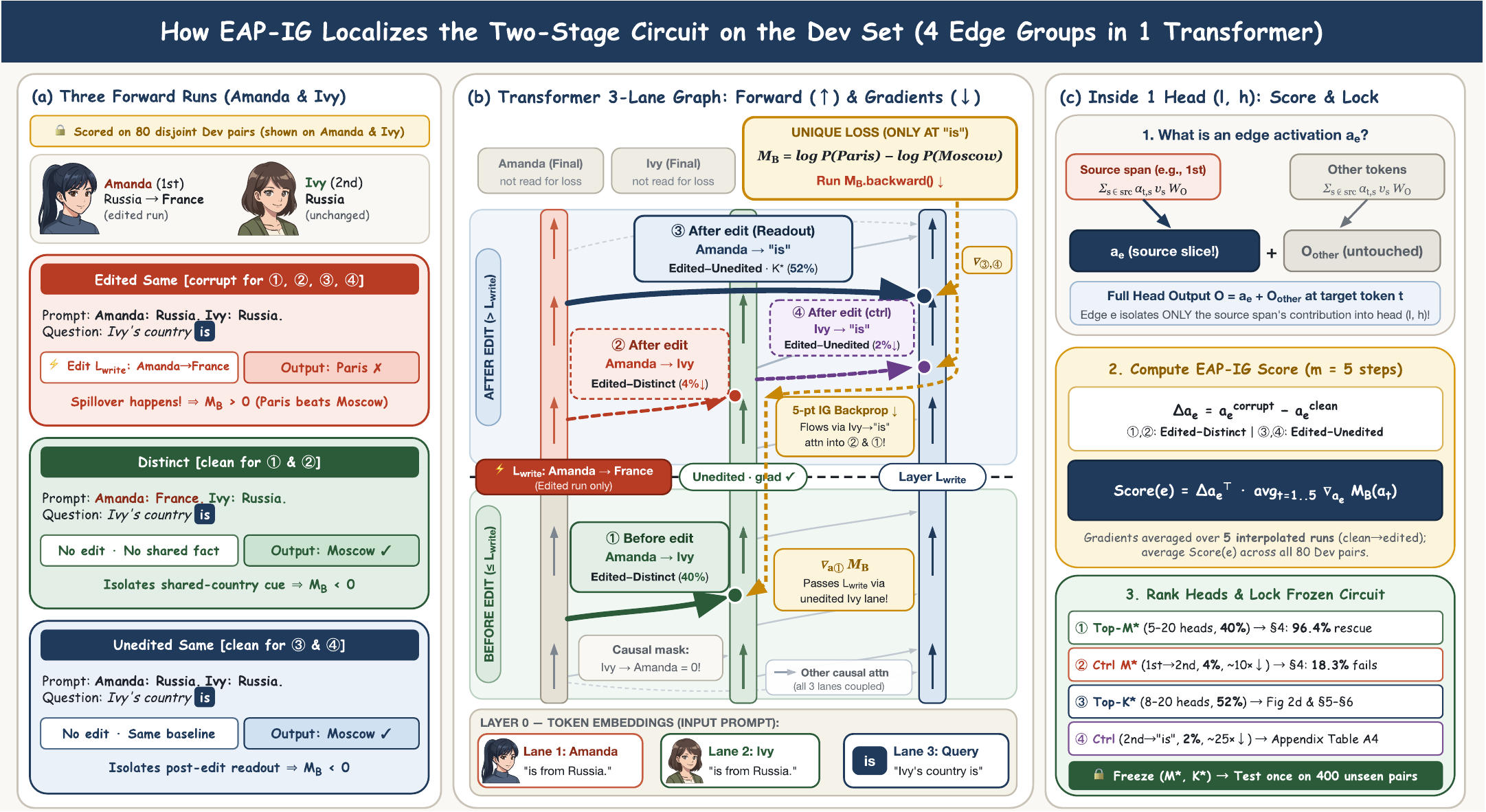}
\caption{\textbf{How \texttt{EAP-IG} localizes all four candidate circuit sites inside one Transformer (scored strictly on the disjoint 80-pair dev set; illustrated on our running Amanda--Ivy example).} \textbf{(a)} Three forward runs (\emph{Amanda} updated from Russia to France at $L_{\mathrm{write}}$; \emph{Ivy} unchanged in Russia; spillover logit margin $\mathcal{M}_B = \log P(\text{Paris}) - \log P(\text{Moscow})$): \textbf{Edited Same} (\texttt{corrupt}) spills over to Paris ($\mathcal{M}_B > 0$), whereas \textbf{Distinct} (\texttt{clean} for \textcircled{1}--\textcircled{2}) and \textbf{Unedited Same} (\texttt{clean} for \textcircled{3}--\textcircled{4}) answer Moscow ($\mathcal{M}_B < 0$). \textbf{(b)} Three-lane Transformer from Layer~0 embeddings to the unique margin $\mathcal{M}_B$ evaluated at ``\texttt{is}''. Thin gray arcs show normal causal self-attention coupling all lanes. Five-point interpolated gradients from $\mathcal{M}_B\texttt{.backward()}$ (gold dashed) flow down from ``\texttt{is}'' to score \textcircled{3} \textbf{Late Readout Heads} ($\text{Amanda}\to\text{``is''}$, $>L_{\mathrm{write}}$, \texttt{Edited$-$Unedited}, Top-$K^*$, $52\%$), \textcircled{4} \textbf{Late Ivy Readout Control} ($\text{Ivy}\to\text{``is''}$, $>L_{\mathrm{write}}$, \texttt{Edited$-$Unedited}, $2\%$), \textcircled{2} \textbf{Late Copy Control} ($\text{Amanda}\to\text{Ivy}$, $>L_{\mathrm{write}}$, \texttt{Edited$-$Distinct}, $4\%$), and---through $\text{Ivy}\to\text{``is''}$ attention and Ivy's unedited residual stream across $L_{\mathrm{write}}$---early \textcircled{1} \textbf{Early Pointer Heads} ($\text{Amanda}\to\text{Ivy}$, $\le L_{\mathrm{write}}$, \texttt{Edited$-$Distinct}, Top-$M^*$, $40\%$). \textbf{(c)} Inside head $(\ell,h)$, $a_e$ isolates the source span's slice of $O = a_e + O_{\mathrm{other}}$; averaging $\Delta a_e^\top \overline{\nabla_{a_e}\mathcal{M}_B}$ across $m=5$ points and 80 dev pairs locks $(M^*, K^*)$ before testing once on 400 unseen test pairs.}
\label{fig:eap-explainer}
\end{figure}

To locate which internal components carry the first person's update into the second's answer---and why sentence order gates spillover---we trace causal pathways strictly on the disjoint 80-pair development set (illustrated below using our running \textbf{Amanda} and \textbf{Ivy} example for consistency; Figure~\ref{fig:eap-explainer}) via \textbf{Edge Attribution Patching with Integrated Gradients} (\texttt{EAP-IG}; \citealp{sundararajan2017axiomatic,syed2024attribution,hanna2024faith}).

Rather than patching hundreds or thousands of attention heads one by one, \texttt{EAP-IG} approximates each candidate attention edge's causal contribution in a single batched pass (Figure~\ref{fig:eap-explainer}c). Let $\mathcal{M}_B = \log P(\text{1st new capital}) - \log P(\text{2nd own capital})$ denote the unchanged partner's spillover logit margin evaluated at the final question token ``\texttt{is}'', and let $a_e^{\mathrm{corrupt}}$ and $a_e^{\mathrm{clean}}$ be the edge-$e$ activation vectors (the source sentence's value-weighted slice of head $(\ell,h)$'s output at the target token, $O = a_e + O_{\mathrm{other}}$) under a spillover run and a clean reference run, respectively. \texttt{EAP-IG} scores every candidate edge $e$ by multiplying its activation shift by the integrated gradient of $\mathcal{M}_B$ along $m=5$ evenly spaced interpolation points $\alpha_t \in [0, 1]$:
\begin{equation}
    \label{eq:eap-ig}
    \mathrm{Score}(e) = \big(a_e^{\mathrm{corrupt}} - a_e^{\mathrm{clean}}\big)^\top \frac{1}{m}\sum_{t=1}^{m} \nabla_{a_e}\mathcal{M}_B\!\left(\alpha_t a^{\mathrm{corrupt}} + (1-\alpha_t)a^{\mathrm{clean}}\right).
\end{equation}
We rank edges by mean score across the 80 development pairs, lock the smallest top-ranked head counts $(M^*, K^*)$ that saturate recovery on the development set, and freeze those exact head indices before viewing the 400 held-out test pairs. Crucially, \texttt{EAP-IG} serves strictly as a development-set candidate generator; every localized head group is validated via exact forward-pass causal interventions on all 400 unseen test pairs rather than gradient approximations alone.

\paragraph{Designing the \texttt{EAP-IG} contrasts.}
Applying Eq.~\eqref{eq:eap-ig} requires two concrete design choices: \emph{which attention edges} to score, and \emph{which clean baseline} to compare against. To make both choices transparent, we trace them on our running Amanda--Ivy example, where Amanda is updated from Russia to France at layer $L_{\mathrm{write}}$ while Ivy remains unchanged in Russia (Figure~\ref{fig:eap-explainer}a--b).

First, which edges should we score? The most intuitive hypothesis for spillover is \emph{post-edit copying}: once Amanda becomes ``France'' at $L_{\mathrm{write}}$, later layers copy ``France'' into Ivy's sentence and then pass that overwritten value from Ivy to ``\texttt{is}''. Yet in a causal Transformer, Amanda's sentence can also reach the answer through early attention into Ivy \emph{before} the edit ($\le L_{\mathrm{write}}$, which causal masking restricts solely to \texttt{Edit-1st} order, Amanda before Ivy) paired with late attention directly from Amanda into the final token ``\texttt{is}'' ($> L_{\mathrm{write}}$, bypassing Ivy). Rather than assuming either route in advance, we score all four structural edge groups: Amanda's three outgoing groups by depth and target (\textcircled{1}--\textcircled{3}), plus Ivy's own late readout into ``\texttt{is}'' (\textcircled{4}) to verify whether the edited ``France'' shift travels out of Ivy.

Second, why do we need two different clean baselines? Before $L_{\mathrm{write}}$, the edited and unedited shared-country prompts are completely identical, so comparing them cannot detect any early encoding signal. To isolate what happens uniquely because Amanda and Ivy start with the same country, we therefore compare the edited run against a \emph{distinct-country} baseline where Amanda is already from France and Ivy is from Russia. Conversely, for late readout edges into ``\texttt{is}'' (\textcircled{3} and \textcircled{4}), we compare the edited run against the \emph{unedited shared-country} baseline; this holds early encoding completely fixed and isolates only the post-edit shift that carries ``France'' into the final answer. The box below summarizes all three runs and four edge groups alongside Figure~\ref{fig:eap-explainer}a--b.

\begin{takeawaybox}[Walkthrough: Three Forward Runs and Four Named Circuit Sites on Amanda \& Ivy]
\small
\textbf{Three forward runs asking \emph{``The capital of Ivy's country is''} (Figure~\ref{fig:eap-explainer}a):}
\begin{itemize}[leftmargin=1.4em,itemsep=1.5pt,topsep=2pt]
    \item \textbf{Edited Same (\texttt{corrupt}, Paris):} ``\emph{Amanda is from Russia. Ivy is from Russia.}'' with Amanda edited to France at $L_{\mathrm{write}}$ ($\mathcal{M}_B > 0$).
    \item \textbf{Distinct (\texttt{clean} \textcircled{1}--\textcircled{2}, Moscow):} ``\emph{Amanda is from France. Ivy is from Russia.}'' with no edit or shared country ($\mathcal{M}_B < 0$).
    \item \textbf{Unedited Same (\texttt{clean} \textcircled{3}--\textcircled{4}, Moscow):} ``\emph{Amanda is from Russia. Ivy is from Russia.}'' with no edit applied ($\mathcal{M}_B < 0$).
\end{itemize}
\vspace{2pt}
\textbf{Four candidate circuit sites (consistent names used throughout the paper; Figure~\ref{fig:eap-explainer}b):}
\begin{itemize}[leftmargin=1.4em,itemsep=1.5pt,topsep=2pt]
    \item \textbf{\textcircled{1} Early Pointer Heads ($\text{Amanda}\to\text{Ivy}$, $L \le L_{\mathrm{write}}$, Top-$M^*$):} Contrasts \textbf{Edited Same} against \textbf{Distinct} to isolate the early shared-country pointer written onto Ivy before any edit (targeted by \textbf{Stage~1 Pointer Blocking} in \S\ref{sec:stage1}). Gradients from $\mathcal{M}_B$ at ``\texttt{is}'' reach these early heads through Ivy's unedited residual stream across $L_{\mathrm{write}}$; under causal masking, they vanish identically whenever Ivy precedes Amanda.
    \item \textbf{\textcircled{2} Late Copy Control ($\text{Amanda}\to\text{Ivy}$, $L > L_{\mathrm{write}}$, matched $M^*$):} Uses the same \textbf{Edited Same} vs.\ \textbf{Distinct} contrast above $L_{\mathrm{write}}$ to test whether Ivy simply copies Amanda's newly written ``France'' after the edit (\S\ref{sec:stage1}).
    \item \textbf{\textcircled{3} Late Readout Heads ($\text{Amanda}\to\text{``is''}$, $L > L_{\mathrm{write}}$, Top-$K^*$):} Contrasts \textbf{Edited Same} against \textbf{Unedited Same} directly into ``\texttt{is}'' to locate the sparse readout ensemble ($8\text{--}20$ heads, $<0.8\%$) that hijacks the final answer (targeted by \textbf{Stage~2 3D Query Steering} in \S\ref{sec:stage2-probes}--\S\ref{sec:stage2-routing}).
    \item \textbf{\textcircled{4} Late Ivy Readout Control ($\text{Ivy}\to\text{``is''}$, $L > L_{\mathrm{write}}$):} Uses the same \textbf{Edited Same} vs.\ \textbf{Unedited Same} contrast from Ivy's sentence into ``\texttt{is}'', testing whether the edited ``France'' shift travels out of Ivy into the final answer (Appendix Table~\ref{tab:mechanistic-closure}).
\end{itemize}
\end{takeawaybox}

Surprisingly, tracing all four sites across all ten models overturns post-edit copying and reveals three principles:
\begin{itemize}[leftmargin=1.5em,itemsep=3pt]
    \item \textbf{Two-stage depth split and extreme sparsity:} Aligning all ten models at $L_{\mathrm{write}}$ (Figure~\ref{fig:exp12}c) reveals a stark split across all four sites: \textcircled{1} \textbf{Early Pointer Heads} ($\le L_{\mathrm{write}}$, Top-$M^*$) and \textcircled{3} \textbf{Late Readout Heads} ($> L_{\mathrm{write}}$, Top-$K^*$) account for $40\%$ and $52\%$ of pooled attribution respectively, whereas both after-edit controls collapse near zero---\textcircled{2} \textbf{Late Copy Control} drops ${\sim}10\times$ to $4\%$ ($3\times\text{--}29\times$ weaker across all ten models, identically $0$ under \texttt{Edit-2nd} order), and \textcircled{4} \textbf{Late Ivy Readout Control} averages just \textbf{$2.0\%$} ($-8.3\%$ to $+8.3\%$, ${\sim}25\times$ weaker than \textcircled{3}; even turning net negative in \texttt{Qwen3-32B} at $-1.8\%$ and \texttt{Gemma3-12B} at $-3.6\%$, reflecting protective heads defending Moscow; Appendix Table~\ref{tab:mechanistic-closure}). Both active sites are tightly concentrated: $50\%$ of Late Readout attribution concentrates in \textbf{fewer than $0.9\%$ of candidate heads above $L_{\mathrm{write}}$} (Gini $= 0.885\text{--}0.961$ for Late Readout Heads, $0.665\text{--}0.887$ for Early Pointer Heads; Figure~\ref{fig:exp12}c, inset).
    \item \textbf{Sparse multi-head ensembles are required (single-head readout is insufficient):} Following \citet{hanna2024faith}, we evaluate exact forward-pass \emph{Late Readout faithfulness} for a candidate subset $C_K$ on the 400 held-out test pairs by letting only the heads in $C_K$ carry their edited activations while freezing all other heads above $L_{\mathrm{write}}$ to the unedited run:
    \begin{equation}
        \mathrm{Faithfulness}(C_K) = \frac{\mathcal{M}_B(C_K) - \mathcal{M}_B(\mathrm{Unedited})}{\mathcal{M}_B(\mathrm{Edited}) - \mathcal{M}_B(\mathrm{Unedited})}.
    \end{equation}
    A single top head ($K=1$) is generally insufficient to recover full spillover (Figure~\ref{fig:exp12}d): only \texttt{Gemma3-12B} ($59.6\%$) and the hybrid \texttt{Qwen3.5-4B/9B} models ($58.3\%\text{--}61.6\%$, where only five late softmax layers exist) show strong single-head concentration, whereas across all four \texttt{Qwen3} scales (\texttt{4B}--\texttt{32B}, $11.9\%\text{--}18.8\%$), \texttt{Qwen2.5-7B} ($9.7\%$), and scaled-up \texttt{Gemma3-27B} (dropping sharply from $59.6\% \to 12.5\%$), a single head recovers under a fifth of the shift. By contrast, the frozen sparse Top-$K^*$ ensemble ($8\text{--}20$ Late Readout Heads, $<0.8\%$ of total heads) recovers \textbf{$83.6\%\text{--}107.1\%$} across eight models ($169.1\%$ in \texttt{Gemma3-12B}, reflecting unretained inhibitory heads whose absence lets $\mathcal{M}_B(C_{K^*})$ overshoot $\mathcal{M}_B(\mathrm{Edited})$), versus $-2.8\%$ to $+1.6\%$ for norm-matched random heads across all nine spillover-active models ($p_{\mathrm{Holm}} \le 7.5\times 10^{-9}$).
    \item \textbf{Softmax gating inside hybrid linear-attention models:} In hybrid \texttt{Qwen3.5-4B} and \texttt{9B}, the 24 recurrent \texttt{GatedDeltaNet} linear-attention layers carry $63\%\text{--}66\%$ of first-order late attribution via state transport. Yet keeping all 24 linear layers edited while resetting \emph{only} the five late softmax layers (\texttt{L15, L19, L23, L27, L31}) to unedited collapses \texttt{Edit-1st} spillover from $90.0\% \to 0.5\%$ ($180 \to 1$) in \texttt{4B} and $69.0\% \to 5.5\%$ ($138 \to 11$) in \texttt{9B}; remarkably, \texttt{4B} and \texttt{9B} share $7/8$ Top-8 Late Readout Heads, led identically by \texttt{L23/H8} and \texttt{L23/H9} (Appendix Figure~\ref{fig:svd-homology}b).
\end{itemize}

\begin{figure}[t]
\centering
\includegraphics[width=\textwidth]{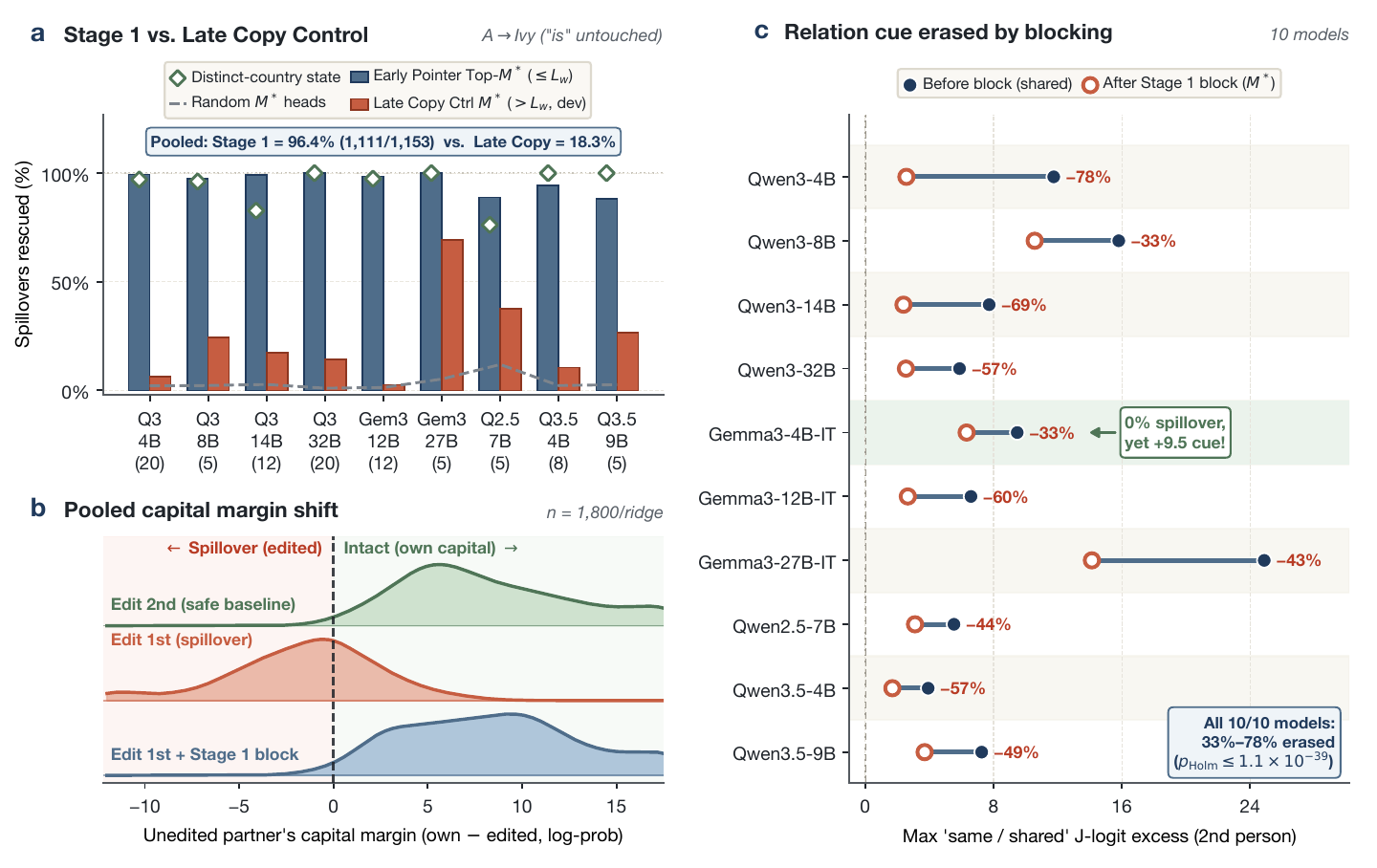}
\caption{\textbf{Stage~1 Pointer Blocking (\textcircled{1}) vs.\ Late Copy Control (\textcircled{2}) ($\text{Amanda}\to\text{Ivy}$, ``\texttt{is}'' untouched) and \texttt{JacobianLens} relation readout across 10 models.} \textbf{(a)} Leaving ``\texttt{is}'' untouched, \textbf{Stage~1 Pointer Blocking} on the Top-$M^*$ ($5\text{--}20$) \textcircled{1} \textbf{Early Pointer Heads} ($\le L_{\mathrm{write}}$, slate blue; rescuing $88\%\text{--}100\%$, pooled $1{,}111/1{,}153 = 96.4\%$, matching distinct-country state replacement diamonds) versus blocking $M^*$ \textcircled{2} \textbf{Late Copy Control} heads ($> L_{\mathrm{write}}$ on dev, terracotta; only $18.3\%$, $46/251$; dev apples-to-apples: $96.8\%$ vs.\ $18.3\%$) and random heads (gray dashed). \textbf{(b)} Pooled nine-model capital-margin distributions for the unedited partner ($n=1{,}800$/ridge): editing person~1 shifts mass across zero into spillover (terracotta), while Stage~1 Pointer Blocking restores the intact regime (slate blue). \textbf{(c)} Paired shift across $10/10$ models showing maximum \texttt{same/shared} \texttt{JacobianLens} logit excess on Ivy's country token before (navy) vs.\ after Stage~1 Pointer Blocking (open terracotta; $33\%\text{--}78\%$ erased, all $p_{\mathrm{Holm}} \le 1.1\times 10^{-39}$, including \texttt{Gemma3-4B-IT}).}
\label{fig:exp3}
\end{figure}

This sharp four-site attribution split---strong \textcircled{1} Early Pointer Heads ($40\%$) and \textcircled{3} Late Readout Heads ($52\%$), yet minimal \textcircled{2} Late Copy Control ($4\%$) and \textcircled{4} Late Ivy Readout Control ($2\%$)---shows that Amanda's edited ``France'' neither enters Ivy nor exits Ivy into ``\texttt{is}'', motivating our hypothesis that ``\texttt{is}'' bypasses Ivy's still-intact ``Russia'' and reads Amanda directly. In \S\ref{sec:stage1}--\S\ref{sec:stage2-routing} and Appendix~\ref{app:closure}, we verify this hypothesis causally, representationally, and directly in attention weights (Figure~\ref{fig:exp3}).

\section[Stage 1: Shared Encoding Pointer]{Stage 1: Spillover Is Planted During Shared Encoding via a \texorpdfstring{\texttt{same/shared}}{same/shared} Pointer}
\label{sec:stage1}

To distinguish \emph{pre-edit deduplication} from \emph{post-edit copying}, we intervene strictly on attention from the first person's sentence to the second person's sentence while keeping the final question token ``\texttt{is}'' completely untouched throughout (Figure~\ref{fig:teaser}a,c, Stage~1).

\subsection{Stage~1 Pointer Blocking Rescues 96.4\% of Spillovers; Blocking Late Copy Control Fails}

First, on the 80-pair development set, we block Amanda's attention into Ivy in the matched $M^*$ \textcircled{2} \textbf{Late Copy Control} heads ($L > L_{\mathrm{write}}$), where Ivy could directly read ``France.'' This rescues only \textbf{$46 / 251$ ($18.3\%$)} of spillovers ($2.5\%\text{--}26.7\%$ in seven of nine models), versus $243/251$ ($96.8\%$) for \textbf{Stage~1 Pointer Blocking} on the same count $M^*$ of \textcircled{1} \textbf{Early Pointer Heads} ($\le L_{\mathrm{write}}$; Figure~\ref{fig:exp3}a).

Second, evaluating frozen \textbf{Stage~1 Pointer Blocking} on the 400 unseen test pairs---blocking Amanda's attention into Ivy across the $M^*$ Early Pointer Heads \emph{before} $L_{\mathrm{write}}$, at layers where both sentences still say Russia---rescues \textbf{$1{,}111 / 1{,}153$ ($96.4\%$)} of all spillovers ($88.1\%\text{--}100.0\%$ per model, e.g., $100/100$ in \texttt{Qwen3-32B}, $48/48$ in \texttt{Gemma3-27B}, $170/180$ in \texttt{Qwen3.5-4B}, and $118/134$ in \texttt{Qwen3.5-9B}; Figure~\ref{fig:exp3}a,b). Norm-matched random early heads fix only $0\text{--}4$ cases (all nine models $p_{\mathrm{Holm}} \le 1.4\times 10^{-17}$). Consistently, replacing Ivy's residual state at $L_{\mathrm{write}}$ with her own ``Russia'' state from the distinct-country donor prompt (where Amanda was France during encoding, so Ivy could not deduplicate against her) restores $365\text{--}400/400$ correct Ivy answers ($400/400$ in both \texttt{Qwen3.5} models).

Together, these causal tests argue strongly against sparse post-edit copying: blocking matched $M^*$ \textcircled{2} Late Copy Control heads after $L_{\mathrm{write}}$ barely helps ($18.3\%$), whereas Stage~1 Pointer Blocking on \textcircled{1} Early Pointer Heads \emph{before} the edit---while both sentences still say ``Russia''---prevents $96.4\%$ of spillovers without ever touching ``\texttt{is}'' (and \S\ref{sec:stage2-probes} will directly confirm representationally that Ivy's stored country is never overwritten). Spillover is therefore planted during early shared-fact encoding itself, raising an immediate question: \emph{what exactly are these Early Pointer Heads writing onto Ivy's country token?}

\subsection{Reading and Erasing the \texttt{same/shared} Relation Cue}

To uncover what Early Pointer Heads write onto Ivy's country token in vocabulary space without coordinate mismatch, we project her hidden state $h_\ell$ through the corpus-average \texttt{JacobianLens} ($W_U J_\ell h_\ell$; \citealp{belrose2023eliciting,gurnee2026verbalizable}), which multiplies layer-$\ell$ activations by the model's average downstream Jacobian $J_\ell$ before the unembedding matrix $W_U$ to produce a \textbf{\texttt{JacobianLens} logit} (\texttt{J-logit}; using verified pre-fitted Wikitext lenses for nine models and natively fitted Jacobians on 120 Wikitext-103 passages for \texttt{Qwen3.5-9B}; Appendix~\ref{app:jlens}).

Evaluating the centered maximum \texttt{J-logit} across six pre-locked relation words (\texttt{same}, \texttt{shared}, \texttt{common}, \texttt{both}, \texttt{identical}, \texttt{equal}) on Ivy's country token at each model's development-locked peak readout layer $L_{\mathrm{rel}} > L_{\mathrm{write}}$ (\texttt{L14}--\texttt{L48}; Appendix Table~\ref{tab:jlens-workspace}) on the 200 \texttt{Edit-1st} test pairs reveals a consistent signature (Figure~\ref{fig:exp3}c):
\begin{itemize}[leftmargin=1.5em,itemsep=2pt]
    \item \textbf{Universal relation cue across all 10/10 models:} When Amanda and Ivy share Russia rather than differing, every single model exhibits a large positive \texttt{J-logit} surge on these relation words ($+3.93$ to $+24.88$ logits; all ten $p_{\mathrm{Holm}} \le 1.6\times 10^{-50}$). Strikingly, this includes behavioral zero-spillover \texttt{Gemma3-4B-IT} ($+9.48$ logits), whose capital margin also shifts $+5.07$ toward Paris (from $-9.64$ to $-4.57$) without crossing zero---explaining why it is merely \emph{sub-threshold}, not immune.
    \item \textbf{Causal erasure:} Applying Stage~1 Pointer Blocking to only the $M^*$ Early Pointer Heads erases \textbf{$33\%\text{--}78\%$} of this \texttt{same}/\allowbreak\texttt{shared} cue across all ten models (all ten $p_{\mathrm{Holm}} \le 1.1\times 10^{-39}$). In \texttt{Qwen3.5-9B}, cues initiated at softmax layers \texttt{L7}/\texttt{L11} amplify across recurrent \texttt{GatedDeltaNet} layers \texttt{L12}--\texttt{L14} to enter the \emph{unconditioned full-vocabulary Top-25} in \textbf{$99.5\%$ ($199/200$)} of matching prompts at layer 15 (versus $0.0\%$ when countries differ; $26.5\%$ in \texttt{Gemma3-12B}; $13.5\%$ in \texttt{Qwen3-8B}), collapsing to $8.5\%$ (and $0.0\%$ in the other six models with non-zero hits) under Stage~1 Pointer Blocking.
\end{itemize}

Stage~1 thus explains the order asymmetry: during shared encoding, causal masking lets only the second person attend to the matching predecessor and stamp a \texttt{same/shared} pointer onto her country token. This raises the next natural question: \emph{once Amanda is updated to France at $L_{\mathrm{write}}$, does this pointer cause Ivy's own stored memory of Russia to be overwritten in deeper layers, or does Ivy's local memory survive intact while retrieval gets hijacked at the question?}

\section[Stage 2 (I): Local Memory vs.\ Broadcast]{Stage 2 (Part I): Local Memory Survives; Hijacking Happens at Question-End Broadcast}
\label{sec:stage2-probes}

\subsection{Zero-Shot Workspace Probes Show 97.8\% Retention of Ivy's Country}

By computing the singular value decomposition (SVD) of each layer's Jacobian $J_\ell$, we identify the high-gain \textbf{broadcast subspace} $P_J$ that captures $90\%$ of downstream Frobenius energy $\|J_\ell\|_F^2$---the effective linear channel through which intermediate representations reach the final output. Notably, $90\%$ of downstream energy compresses into just $r_{90} = 2.0\%\text{--}3.2\%$ of model width $d_{\mathrm{model}}$ in \texttt{Gemma3-IT} and $10.8\%\text{--}17.9\%$ in \texttt{Qwen} models (Appendix Figure~\ref{fig:svd-homology}a; Appendix Table~\ref{tab:jlens-workspace}).

\begin{figure}[t]
\centering
\includegraphics[width=\textwidth]{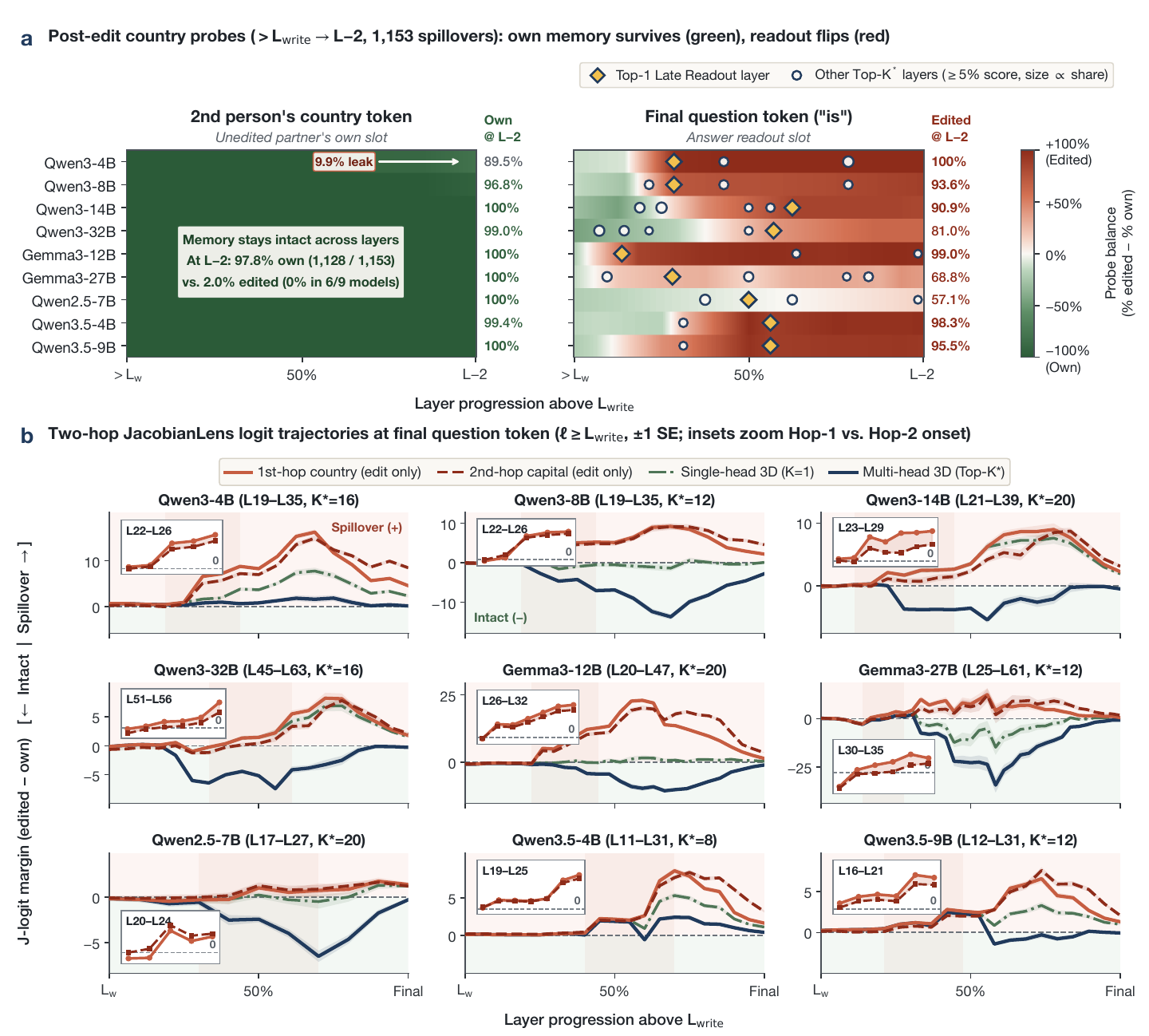}
\caption{\textbf{Zero-shot \texttt{JacobianLens} workspace probing, Late Readout alignment, and two-hop trajectories across nine models (400-pair test).} \textbf{(a)} Paired diverging heatmaps showing probe balance ($\%\text{ edited} - \%\text{ own}$, $-100\%$ green = own to $+100\%$ red = edited) inside the high-gain broadcast subspace $P_J$ across layers above $L_{\mathrm{write}}$ ($> L_{\mathrm{write}} \to L{-}2$) on all $1{,}153$ spillovers. On Ivy's country token (\emph{left}), local memory stays green, retaining her own country in \textbf{$97.8\%$ ($1{,}128/1{,}153$)} at $L{-}2$ vs.\ $2.0\%$ edited ($0.0\%$ flip in $6/9$ models; \texttt{Own @ L$-$2}). On ``\texttt{is}'' (\emph{right}), readout flips red ($57.1\%\text{--}100.0\%$ at $L{-}2$) right where frozen \textcircled{3} \textbf{Late Readout Heads} (Top-$K^*$) act (gold diamonds = Top-1; white circles = other Top-$K^*$ layers $\ge 5\%$). \textbf{(b)} Two-hop \texttt{JacobianLens} logit margins (edited $-$ own, mean $\pm 1\text{ SE}$) at ``\texttt{is}'': insets show Hop~1 country (terracotta) rising ahead of Hop~2 capital (dashed); single-head steering ($K{=}1$, olive) stalls above zero, while multi-head Stage~2 3D Query Steering (Top-$K^*$, navy) pulls trajectories back into the intact regime.}
\label{fig:exp4}
\end{figure}

To check whether Ivy's stored country is overwritten after $L_{\mathrm{write}}$, we train linear country classifiers strictly inside $P_J$ on the 80 \emph{distinct-country} development prompts (which never experience spillover), freeze them, and evaluate them \textbf{zero-shot} across all layers above $L_{\mathrm{write}}$ up to the penultimate layer ($\ell = L-2$) on all \textbf{$1{,}153$ strict spillover pairs} in the held-out test set. Plotting the net probe balance ($\%\text{ edited} - \%\text{ own}$) side by side across two token windows yields an immediate split (Figure~\ref{fig:exp4}a):
\begin{itemize}[leftmargin=1.5em,itemsep=2pt]
    \item \textbf{Window 1 (Ivy's own country token):} Even at the final probed layer ($\ell = L-2$), Ivy's country token still decodes Russia in \textbf{$97.8\%$ ($1{,}128 / 1{,}153$)} of spillovers, flipping to Amanda's new country in only $2.0\%$ ($23/1{,}153$). In \textbf{six of nine active models} (\texttt{Qwen3-14B/32B}, \texttt{Gemma3-12B/27B}, \texttt{Qwen2.5-7B}, \texttt{Qwen3.5-9B}), it flips in \textbf{$0.0\%$}; minor late leakage appears mainly in compact \texttt{Qwen3-4B} ($9.9\%$).
    \item \textbf{Window 2 (Final question token):} In sharp contrast, the same frozen probe at the final token (``\texttt{is}'') begins neutral or own-leaning after $L_{\mathrm{write}}$ and flips sharply to Amanda's new country in \textbf{$57.1\%\text{--}100.0\%$} of spillovers across all nine models. Overlaying each model's frozen \textcircled{3} \textbf{Late Readout Heads} (Top-$K^*$) onto Figure~\ref{fig:exp4}a (\emph{right}) reveals exact layer alignment in all nine models: the green-to-red flip occurs right as dominant heads fire (\texttt{L24} in \texttt{Qwen3-4B/8B}, \texttt{L25}--\texttt{26}/\texttt{L32} in \texttt{14B}, \texttt{L49}--\texttt{56} in \texttt{32B}, \texttt{L27} in \texttt{Gemma3-12B}, \texttt{L31/L37} in \texttt{27B}, \texttt{L21}--\texttt{22} in \texttt{Qwen2.5-7B}, \texttt{L19/L23} in \texttt{Qwen3.5}).
\end{itemize}

Taken together, these zero-shot probes rule out memory corruption: Ivy's own token keeps storing ``Russia'' right up to $L{-}2$, while the flip to Amanda's new country happens only at the final question token ``\texttt{is}'' precisely where \textcircled{3} Late Readout Heads fire. Yet answering ``\emph{The capital of Ivy's country is}'' requires two sequential reasoning hops at ``\texttt{is}''---retrieving a country (Hop~1) and mapping it to its capital (Hop~2)---raising the question of \emph{which hop is hijacked first}.

\subsection{Two-Hop Trajectories Pinpoint First-Hop Hijacking at the Final Token}

To separate these two hops directly at ``\texttt{is}'', we trace \texttt{JacobianLens} logit margins for country ($\text{Hop~1: France} - \text{Russia}$) and capital ($\text{Hop~2: Paris} - \text{Moscow}$) across $\ell \ge L_{\mathrm{write}}$ (Figure~\ref{fig:exp4}b). Across all nine active models, the Hop~1 country margin (terracotta) rises and crosses zero \emph{ahead of or alongside} the Hop~2 capital margin (dashed rust; zoomed onset insets) before Hop~2 overtakes in the final layers. Notably, compact 28-layer \texttt{Qwen2.5-7B} leaves the shortest runway above $L_{\mathrm{write}}$ ($10$ layers, \texttt{L18}--\texttt{L27} after $L_{\mathrm{write}}{=}17$), compressing both hops into a simultaneous zero-crossing with a shallow spillover margin ($+1.2\text{--}1.8$ logits; $57.1\%$ edited vs.\ $42.9\%$ own at $L{-}2$)---foreshadowing why Stage~2 3D Query Steering alone rescues $100\%$ of its spillovers in \S\ref{sec:stage2-routing}. Together with Window~1 above, the physical picture is unambiguous: Ivy's ``Russia'' token retains Russia through the end, while ``\texttt{is}'' gets hijacked on \textbf{Hop~1} (``France'') and faithfully completes \textbf{Hop~2} (``France $\to$ Paris''; Figure~\ref{fig:teaser}a).

This naturally raises a sharper test: \emph{if Ivy's memory of Russia is still intact and only the question-end readout is pointing at the wrong person, can we repair spillover purely by steering the final query---without touching any keys, values, or Amanda's edit?}

\section[Stage 2 (II): 3D Query Steering]{Stage 2 (Part II): A 3D Positional Subspace Governs Bidirectional Source Routing}
\label{sec:stage2-routing}

\begin{figure}[!htbp]
\centering
\includegraphics[width=\textwidth]{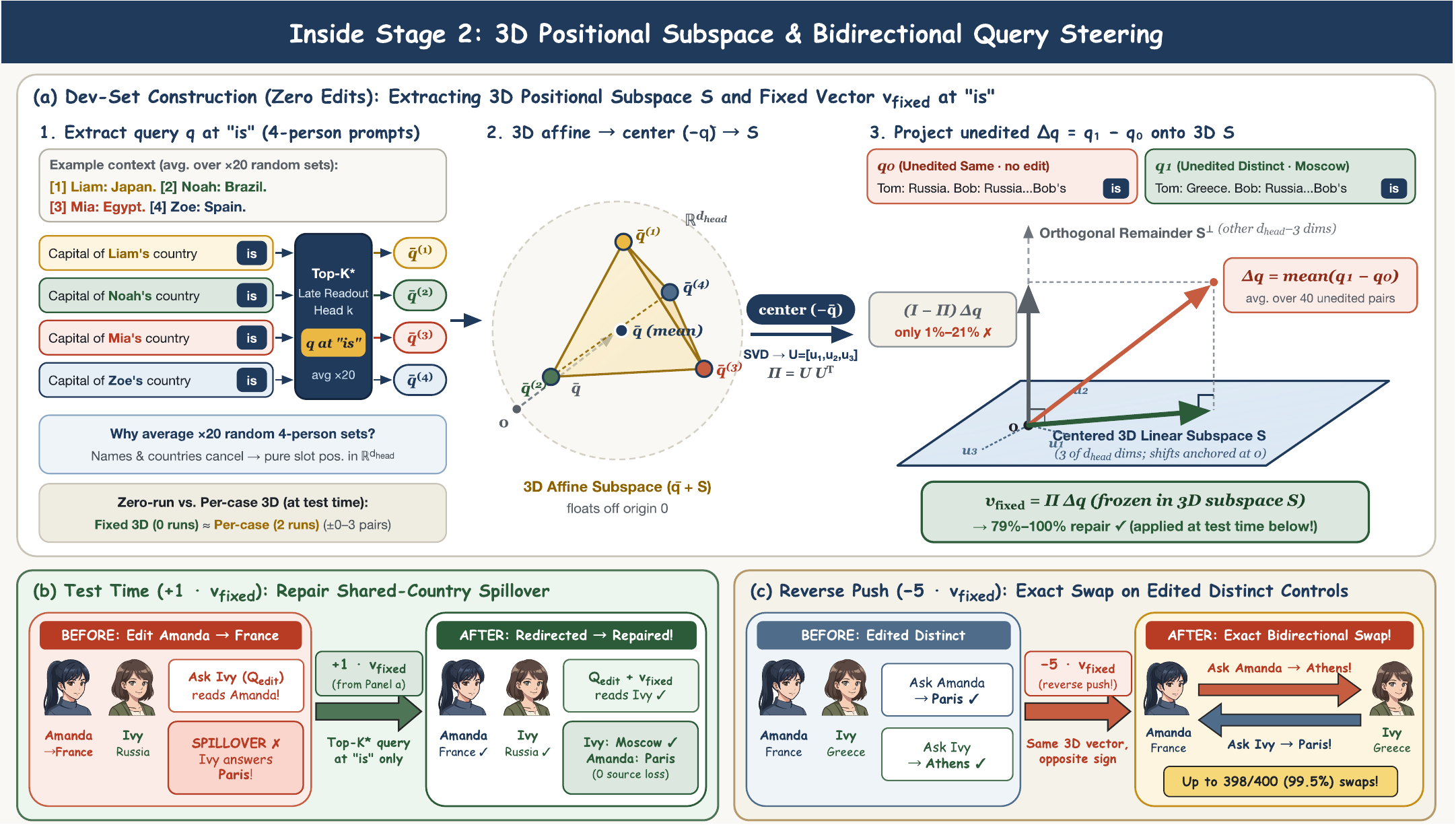}
\caption{\textbf{Geometric construction and bidirectional test-time action of Stage~2 3D Query Steering.} \textbf{(a)} Development-only construction with zero edits: (1)~extracting \textcircled{3} Late Readout Head (Top-$K^*$) final-token (``\texttt{is}'') queries across 20 four-person prompts averages out names and countries into four slot centroids $\bar{q}^{(1)},\dots,\bar{q}^{(4)} \in \mathbb{R}^{d_{\mathrm{head}}}$ (head dimension $d_{\mathrm{head}}$); (2)~centering ($-\bar{q}$) shifts this 3D affine hull ($\bar{q} + S$) to the origin to form linear subspace $S$ with orthonormal basis $U = [u_1,u_2,u_3]$ and projector $\Pi = U U^\top$; (3)~projecting the unedited dev query contrast $\Delta q = \mathrm{mean}(q_1 - q_0)$ onto $S$ yields the fixed 3D steering vector $v_{\mathrm{fixed}} = \Pi \Delta q$ ($79\%\text{--}100\%$ repair), while the orthogonal remainder $(I-\Pi)\Delta q \in S^\perp$ repairs only $1\%\text{--}21\%$. \textbf{(b)} At test time, Stage~2 3D Query Steering ($+1\cdot v_{\mathrm{fixed}}$ at ``\texttt{is}'') redirects readout back to Ivy (restoring Moscow, zero loss on Paris). \textbf{(c)} Reversing it ($-5\cdot v_{\mathrm{fixed}}$) on edited distinct-country controls swaps answers bidirectionally (Amanda $\to$ Athens, Ivy $\to$ Paris) in up to $398/400$ ($99.5\%$).}
\label{fig:3d-explainer}
\end{figure}

\begin{figure}[!htbp]
\centering
\includegraphics[width=0.96\textwidth]{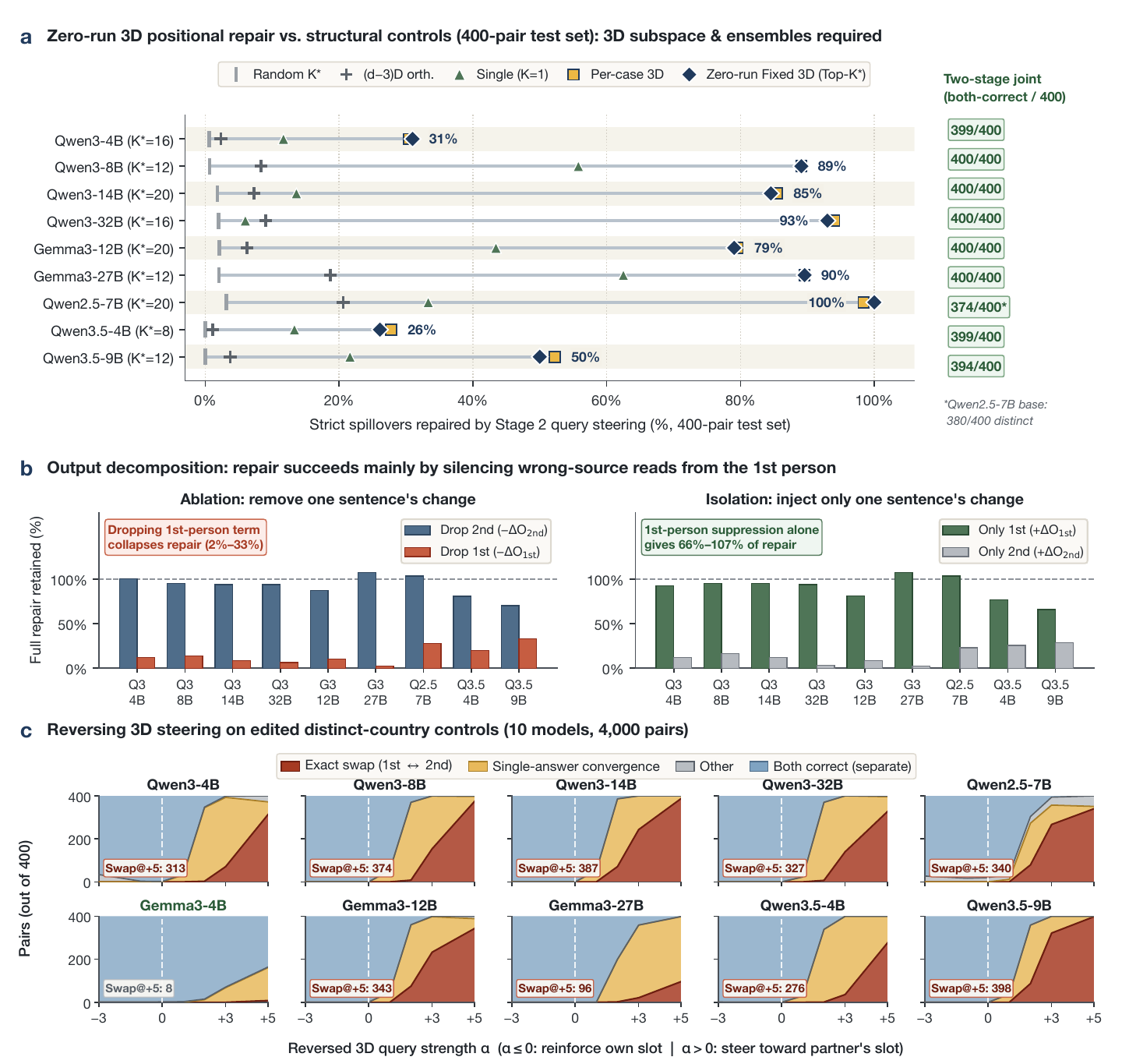}
\caption{\textbf{Zero-run Stage~2 3D Query Steering, structural controls, output decomposition, and bidirectional answer swapping across all models (400-pair test set).} \textbf{(a)} Strict spillover repair across all nine active models on one unified denominator: norm-matched random $K^*$ heads ($0\%\text{--}3\%$), $(d_{\mathrm{head}}{-}3)$D orthogonal remainder ($1\%\text{--}21\%$), single-head $K{=}1$ (collapsing $56\% \to 6\%$ across \texttt{Qwen3-8B}--\texttt{32B}), per-case 3D steering vectors (gold squares), and zero-run fixed 3D steering vectors ($K^*$, navy diamonds; matching per-case 3D within $0\text{--}3$ pairs). Right column reports full two-stage joint accuracy ($394\text{--}400/400$ both-correct; $374/400$ in \texttt{Qwen2.5-7B} against its $380/400$ distinct baseline; Appendix Table~\ref{tab:controls-decomposition}). \textbf{(b)} Sentence-level output decomposition relative to full Stage~2 repair ($100\%$): removing the Amanda-suppression term ($-\Delta O_{\mathrm{1st}}$) collapses repair to $2\%\text{--}33\%$ (\emph{left}), whereas adding only $+\Delta O_{\mathrm{1st}}$ to the unsteered edit reproduces $66\%\text{--}107\%$ of full repair (\emph{right}). \textbf{(c)} Reversed 3D dose-response sweeps ($\alpha \in [-3, +5]$) across \emph{all ten models} on edited distinct-country controls ($4{,}000$ pairs; inset badges show exact bidirectional swaps at $\alpha=+5$).}
\label{fig:exp56}
\end{figure}

Section~\ref{sec:stage2-probes} showed that Ivy's country stays intact while ``\texttt{is}'' gets pulled onto Amanda's sentence on Hop~1. Because attention at ``\texttt{is}'' is governed by each \textcircled{3} \textbf{Late Readout Head}'s query $q_k$, we test whether steering \emph{only} those queries---without touching keys, values, or Amanda's edit---redirects readout back to Ivy. Below, we isolate a pure \textbf{3D positional subspace} in $q_k$ (Figure~\ref{fig:3d-explainer}) and verify \textbf{Stage~2 3D Query Steering} across repair, output decomposition, and answer swapping (Figure~\ref{fig:exp56}).

\subsection{Extracting a Pure 3D Positional Subspace and Four Fixed 3D Steering Vectors}

An attention head's final-token query vector $q_k \in \mathbb{R}^{d_{\mathrm{head}}}$ mixes entity identity, country semantics, syntax, and sentence position. To test whether sentence-slot routing resides in a low-dimensional linear subspace of $\mathbb{R}^{d_{\mathrm{head}}}$---and to isolate purely positional shifts without exposing the intervention to any edited fact---we construct a frozen projector and four fixed 3D steering vectors in two development-only steps using \emph{100\% unedited prompts} without viewing any edited test cases (Figure~\ref{fig:3d-explainer}a):
\begin{enumerate}[leftmargin=1.5em,itemsep=2pt]
    \item \textbf{From a 3D affine slot hull to a centered 3D positional subspace ($\Pi_k$):} Using 20 completely independent \emph{four-person} prompts (distinct names and countries in slots 1--4), we query each slot separately and average the final-token (``\texttt{is}'') query vector of each \textcircled{3} Late Readout Head $k \in \text{Top-}K^*$ across the 20 random groups. Averaging cancels entity and country semantics, leaving four positional centroids $\bar{q}_k^{(1)},\dots,\bar{q}_k^{(4)} \in \mathbb{R}^{d_{\mathrm{head}}}$. Because these four points do not pass through the origin, they span a \textbf{3D affine subspace} ($\bar{q}_k + S_k$). Subtracting their grand mean $\bar{q}_k = \frac{1}{4}\sum_{s=1}^4 \bar{q}_k^{(s)}$ centers the hull at the origin, yielding the centered \textbf{3D positional subspace} $S_k \subset \mathbb{R}^{d_{\mathrm{head}}}$ (rank $\le 3$ since the four centered columns sum to zero). Applying SVD produces three orthonormal basis vectors $U_k = [u_{1}, u_{2}, u_{3}] \in \mathbb{R}^{d_{\mathrm{head}}\times 3}$, an orthogonal projector $\Pi_k = U_k U_k^\top$ onto $S_k$, and the complementary projector $I - \Pi_k$ onto the $(d_{\mathrm{head}}-3)$-dimensional orthogonal remainder $S_k^\perp$ used for structural controls.
    \item \textbf{Four fixed 3D steering vectors ($v_{\mathrm{fixed},k}^{(c)}$):} On the 80 unedited development pairs (40 \texttt{Edit-1st}, 40 \texttt{Edit-2nd}; distinct names and countries, never Amanda or Ivy), querying sentence~1 (\texttt{Ask-1st}) or sentence~2 (\texttt{Ask-2nd}) forms \textbf{four stratified cells} of 40 prompts ($c \in \{1,2,3,4\}$: \texttt{Ask-1st} in $c{\in}\{1,4\}$; \texttt{Ask-2nd} in $c{\in}\{2,3\}$). For each prompt $x$, we run two \emph{unedited} versions (Box~1): a shared-country prompt giving $q_{0,k}(x)$ (e.g., \emph{``Tom: Russia. Bob: Russia $\dots$ Bob's country is''}, already pulled toward slot~1) and a matched distinct-country control giving $q_{1,k}(x)$ (\emph{``Tom: Greece. Bob: Russia $\dots$ Bob's country is''}, firmly on slot~2, same answer). Projecting $q_{1,k}(x) - q_{0,k}(x)$ onto $S_k$ and averaging over cell $c$ yields:
    \begin{equation}
        v_{\mathrm{fixed},k}^{(c)} = \Pi_k \, \operatorname{mean}_{x \in \mathcal{D}_{\mathrm{dev}}^{(c)}}\!\big(q_{1,k}(x) - q_{0,k}(x)\big) \in S_k, \qquad c \in \{1,2,3,4\}.
    \end{equation}
\end{enumerate}

What do these fixed 3D vectors physically encode? Because no edit is ever applied when fitting Eq.~(3), the two \texttt{Ask-1st} cells ($v^{(1)}, v^{(4)}$; $\cos = +0.996\text{ to }+1.000$, concatenated across Top-$K^*$) and two \texttt{Ask-2nd} cells ($v^{(2)}, v^{(3)}$; $\cos = +0.999\text{ to }+1.000$) are virtually identical half-sample estimates of \textbf{just two physical vectors} (\texttt{Ask-1st} vs.\ \texttt{Ask-2nd}; we keep four cells only to mirror our $2\times 2$ benchmark stratification). Crucially, \textbf{test-time lookup depends solely on which sentence is queried (\texttt{Ask-1st} vs.\ \texttt{Ask-2nd})---never on which person was edited}. Comparing directly against the pure slot-1-to-slot-2 axis $d_{12} = \bar{q}^{(2)} - \bar{q}^{(1)}$ (from the four-person prompts) reveals opposite-pointing \emph{slot-separation pushes}: \texttt{Ask-2nd} points along $+d_{12}$ ($\cos = +0.93\text{ to }+0.99$ in nine active models; $+0.82$ in \texttt{Gemma3-4B-IT}), pushing attention off sentence~1 onto sentence~2, whereas \texttt{Ask-1st} points along $-d_{12}$ ($\cos = -0.69\text{ to }-0.95$; direct $\cos(\texttt{Ask-1st}, \texttt{Ask-2nd}) = -0.57\text{ to }-0.92$), pushing off sentence~2 onto sentence~1. Because Stage~1 pulls sentence~2 much harder than sentence~1, \texttt{Ask-2nd} is $1.35\times\text{--}3.33\times$ longer than \texttt{Ask-1st} in nine models ($0.90\times$ in \texttt{Qwen2.5-7B}). At test time, \textbf{Stage~2 3D Query Steering} needs \emph{zero extra runs}: adding $+v_{\mathrm{fixed},k}^{(c)}$ ($\alpha{=}1$) for the queried slot swings readout off Amanda back onto Ivy without touching keys, values, or the edit, preserving Amanda's ``Paris'' with zero source loss (Figure~\ref{fig:teaser}c; Figure~\ref{fig:3d-explainer}b).

\subsection{Multi-Head Repair, Structural Controls, and Two-Stage Synergy}

Applying Stage~2 3D Query Steering ($+v_{\mathrm{fixed},k}^{(c)}$, $\alpha{=}1$) on the 400 activation-edited test pairs alongside six structural controls (Figure~\ref{fig:exp56}a; exact counts in Appendix Table~\ref{tab:controls-decomposition}) establishes three consistent findings:
\begin{enumerate}[leftmargin=1.5em,itemsep=3pt]
    \item \textbf{Strong zero-run repair and the multi-head scale transition:} Across \texttt{Qwen3-8B} $\to$ \texttt{14B} $\to$ \texttt{32B}, steering one head ($K=1$) collapses from $56\% \to 14\% \to 6\%$---matching Figure~\ref{fig:exp4}b---whereas steering all Top-$K^*$ Late Readout Heads ($12\text{--}20$ heads, $<0.8\%$) repairs \textbf{$89\%$, $85\%$, and $93\%$} with $0$ source losses and $0$ damage ($p_{\mathrm{Holm}} \le 1.1\times 10^{-16}$); on \texttt{Gemma3-12B/27B} and \texttt{Qwen2.5-7B}, the same vectors fix \textbf{$79\%\text{--}100\%$}, reaching a full \textbf{$100\%$ ($63/63$)} repair in \texttt{Qwen2.5-7B} (\S\ref{sec:stage2-probes}).
    \item \textbf{Tight structural controls:} Because per-prompt 3D vectors align tightly across names and countries (mean-to-norm alignment $0.94\text{--}0.99$ across all nine active models), zero-run fixed 3D steering vectors match per-case 3D steering vectors (two unedited helper runs per prompt) within $0\text{--}3$ pairs. Orthogonal $(I - \Pi_k)(q_{1,k}-q_{0,k})$ fixes only \textbf{$1\%\text{--}21\%$} ($p_{\mathrm{Holm}} \le 0.031$), random heads fix \textbf{$0\%\text{--}3\%$} ($p_{\mathrm{Holm}} \le 2.7\times 10^{-12}$), and distinct controls incur $0$ damage in $8/9$ models ($1$ in \texttt{Qwen2.5}).
    \item \textbf{Why compact and hybrid models benefit from two-stage synergy:} In compact \texttt{Qwen3-4B} (where Ivy's country token showed $9.9\%$ late leakage in \S\ref{sec:stage2-probes}) and recurrent hybrid \texttt{Qwen3.5-4B/9B} (where 24 linear-attention layers recursively mix early pointers into ongoing states), Stage~2 3D Query Steering alone fixes $26\%\text{--}50\%$ of spillovers. Combining \textbf{Stage~1 Pointer Blocking} ($M^*$) with \textbf{Stage~2 3D Query Steering} closes both pathways, restoring \textbf{$386\text{--}400/400$} both-correct pairs in the primary locked arm (\textbf{$399\text{--}400/400$} in the pre-registered $K{=}5$/$K^*$ joint arm; Table~\ref{tab:ten-model-overview}) across all \texttt{Qwen3} and \texttt{Gemma3} models and \textbf{$395/400$} and \textbf{$393/400$} (\textbf{$399$} and \textbf{$394$}) in \texttt{Qwen3.5-4B/9B} with $0$ new damage ($372/400$, $374$ joint, in \texttt{Qwen2.5-7B} against its $380/400$ distinct baseline; all nine $p_{\mathrm{Holm}} \le 1.3\times 10^{-15}$).
\end{enumerate}

\paragraph{Direct attention-shift and Stage~2 hard-blocking controls (Appendix~\ref{app:closure}, Table~\ref{tab:mechanistic-closure}).}
Two ten-model controls confirm how Stage~2 acts and why mask-free 3D steering beats blind blocking. First, on \texttt{Edit-1st}/\texttt{Ask-2nd} ($n{=}200$), sharing a country \emph{before any edit} jumps \textcircled{3} Top-$K^*$ attention onto Amanda by \textbf{$3.45\times$} ($6.2\% \to 21.4\%$, all $10/10$ models $p \le 8.1\times 10^{-42}$) while draining Ivy ($36.4\% \to 26.2\%$); adding mask-free $+v_{\mathrm{fixed},k}^{(c)}$ halves Amanda attention (\textbf{$-49.4\%$}, $22.0\% \to 11.1\%$, $200/200$ pairs in all $10/10$ models, $p = 1.2\times 10^{-60}$). Second, conditionally hard-blocking the non-queried sentence at ``\texttt{is}'' on only the $<0.8\%$ Top-$K^*$ heads repairs \textbf{$100.0\%$ ($668/668$)} across all six standard 7B--32B models ($88.1\%$ pooled), matching masking \emph{all} late softmax heads ($86.4\%$; $50.6\%\text{--}57.5\%$ ceiling in hybrid \texttt{Qwen3.5}) vs.\ just \textbf{$0.78\%$ ($9/1{,}153$)} on random $K^*$ heads ($p \le 1.7\times 10^{-18}$). Yet unlike Stage~1, \emph{unconditional} Sentence~1 blocking ruins \texttt{Ask-1st} ($82.2\%$ source losses; $2{,}247/4{,}000$ distinct damages), whereas mask-free 3D steering approaches the oracle ceiling ($87.1\%$ on 7B--32B) with zero entity-span parsing and zero source loss.

\subsection{Repair Works by Suppressing Wrong-Source Reads, and Reversing It Swaps Distinct Answers}

Two final causal tests confirm that this 3D subspace acts as a genuine bidirectional source-routing wheel:

\paragraph{Output decomposition: turning down Amanda ($\Delta O_{\mathrm{1st}}$) vs.\ turning up Ivy ($\Delta O_{\mathrm{2nd}}$).}
When Stage~2 3D Query Steering shifts attention off Amanda's sentence onto Ivy's sentence, which half actually drives repair---\emph{turning down} wrong reads from Amanda, or \emph{turning up} right reads from Ivy? Because keys and values remain untouched under query steering, the total output change $\Delta O = O^{\mathrm{steered}} - O^{\mathrm{edit}}$ of each Late Readout Head comes solely from changed attention weights $\Delta w_j = w_j^{\mathrm{steered}} - w_j^{\mathrm{edit}}$ and splits exactly by source sentence:
\begin{equation}
    \Delta O = \underbrace{\sum_{j \in \text{1st sentence}} \Delta w_j V_j}_{\Delta O_{\mathrm{1st}}\text{ (turn down Amanda)}} + \underbrace{\sum_{j \in \text{2nd sentence}} \Delta w_j V_j}_{\Delta O_{\mathrm{2nd}}\text{ (turn up Ivy)}} + \Delta O_{\mathrm{other}}.
\end{equation}
To measure each term's causal share, we benchmark every partial intervention against two clear anchors: \textbf{$0\%$} is the broken unsteered edited output $O^{\mathrm{edit}}$, and \textbf{$100\%$} is the number of spillovers repaired by full Stage~2 steering $O^{\mathrm{steered}}$ (e.g., $94$ repaired spillovers in \texttt{Qwen3-32B}; Figure~\ref{fig:exp56}b, Appendix Table~\ref{tab:controls-decomposition}). Running two symmetric tests yields an unmistakable asymmetry:
\begin{itemize}[leftmargin=1.5em,itemsep=2pt]
    \item \textbf{Necessity (ablation from $100\%$ full repair; Figure~\ref{fig:exp56}b, \emph{left}):} Starting from the repaired output $O^{\mathrm{steered}}$ and removing Amanda suppression ($O^{\mathrm{steered}} - \Delta O_{\mathrm{1st}}$) collapses repair from $100\%$ down to \textbf{$2\%\text{--}33\%$} across all nine models (e.g., $94 \to 6$ in \texttt{Qwen3-32B}; all $p_{\mathrm{Holm}} \le 3.9\times 10^{-11}$), whereas removing Ivy boosting ($O^{\mathrm{steered}} - \Delta O_{\mathrm{2nd}}$) retains \textbf{$70\%\text{--}107\%$}.
    \item \textbf{Sufficiency (isolation from $0\%$ broken edit; Figure~\ref{fig:exp56}b, \emph{right}):} Starting from the unsteered edited output $O^{\mathrm{edit}}$ and adding \emph{only} Amanda suppression ($O^{\mathrm{edit}} + \Delta O_{\mathrm{1st}}$) reproduces \textbf{$66\%\text{--}107\%$} of full repair (e.g., $88/94$ in \texttt{Qwen3-32B}), compared to just \textbf{$2\%\text{--}29\%$} when adding only Ivy boosting ($O^{\mathrm{edit}} + \Delta O_{\mathrm{2nd}}$; e.g., $3/94$ in \texttt{Qwen3-32B}). (Ratios reach up to $107\%$ in \texttt{Gemma3-27B}, $46/43$, when omitting minor residual interference from $\Delta O_{\mathrm{2nd}}$ rescues 2--3 extra borderline pairs.)
\end{itemize}
Consistent with \S\ref{sec:stage2-probes} showing that Ivy's local memory is already intact, Stage~2 3D Query Steering succeeds primarily by \emph{silencing the interfering readout from Amanda's sentence}.

\paragraph{Bidirectional answer swapping.}
Because $+v_{\mathrm{fixed},k}^{(c)}$ pushes each queried slot \emph{away} from its partner, negating the same two opposite-pointing vectors ($-\alpha v_{\mathrm{fixed},k}^{(c)}$) pushes \emph{both} queries directly toward the opposite sentence---\texttt{Ask-2nd} toward slot~1 and \texttt{Ask-1st} toward slot~2. We sweep $\alpha \in [-3, +5]$ on the 400 \emph{activation-edited distinct-country} controls (200 \texttt{Edit-1st}, 200 \texttt{Edit-2nd}; e.g., Amanda edited to France, Ivy in Greece; $99.5\%\text{--}100\%$ separate at $\alpha{=}0$; Figure~\ref{fig:teaser}d, Figure~\ref{fig:3d-explainer}c, Figure~\ref{fig:exp56}c):
\begin{itemize}[leftmargin=1.5em,itemsep=2pt]
    \item \textbf{$\alpha \le 0$ (reinforcing own slot; specificity control):} Both queries stay cleanly separated at $99.5\%\text{--}100\%$, confirming that forward steering ($\alpha{=}{-}1$ on this reversed axis) never harms distinct-country edits.
    \item \textbf{$\alpha = +3$ (longer \texttt{Ask-2nd} crosses first $\to$ amber convergence wedge):} Across all eight multi-head models, $89.3\%\text{--}100.0\%$ of pairs leave separate readout ($p_{\mathrm{Holm}} \le 7.5\times 10^{-107}$; single-head \texttt{Gemma3-4B-IT}: $68/400$, $p_{\mathrm{Holm}} = 6.1\times 10^{-20}$). Because \texttt{Ask-2nd} is longer ($35\%\text{--}46\%$ of $\|d_{12}\|$) than \texttt{Ask-1st} ($9\%\text{--}23\%$, except $37\%$ in \texttt{Qwen2.5-7B}), sentence~2 crosses the slot boundary onto sentence~1 \emph{first} while sentence~1 has not yet crossed---so both queries temporarily land on sentence~1 (forming the amber convergence wedge, which splits ${\sim}50{:}50$ between both-edited on \texttt{Edit-1st} and both-unedited on \texttt{Edit-2nd}; the \texttt{2nd/1st} norm ratio predicts $\alpha{=}+3$ swap counts across all ten models at $r = -0.855$).
    \item \textbf{$\alpha = +5$ (shorter \texttt{Ask-1st} crosses too $\to$ exact bidirectional swap):} Pushing harder carries the shorter \texttt{Ask-1st} vector across the boundary onto sentence~2 as well, completing \textbf{exact bidirectional swaps} (Amanda $\to$ Athens, Ivy $\to$ Paris) in $313\text{--}387/400$ across \texttt{Qwen3}, $343/400$ in \texttt{Gemma3-12B}, $340/400$ in \texttt{Qwen2.5-7B}, $276/400$ in \texttt{Qwen3.5-4B}, and \textbf{$398/400$ ($99.5\%$)} in \texttt{Qwen3.5-9B} ($96$ swaps plus $302$ single-answer convergences---split exactly $151{:}151$ between both-edited and both-unedited---in \texttt{Gemma3-27B}, matching its $2.50\times$ ratio; ten-model $r = -0.811$).
\end{itemize}

Together, these two tests prove that this 3D subspace is not a one-way repair patch or surface-word trick, but a genuine \textbf{bidirectional sentence-slot routing dial}: forward steering repairs spillover by silencing wrong-source reads from sentence~1, while reversing the same axis swaps two distinct internal facts---even when Amanda's ``France'' exists only as an activation edit rather than literal text.

Up to this point, we have used single-layer activation replacement as a controlled probe. In practice, however, engineers update models through parametric weight editing, activation steering, or in-context prompts. Do those real-world paradigms trigger the exact same shared-source circuit---and can our frozen synthetic-task circuits repair them zero-shot?

\FloatBarrier
\section[Cross-Paradigm Knowledge Editing]{Beyond Activation Probes: Cross-Paradigm Editing and a Double Dissociation}
\label{sec:editing}

We evaluate \textbf{six mainstream editing methods} spanning three distinct paradigms across all ten models on two tracks (Figure~\ref{fig:exp7}; complete per-model audit in Appendix Table~\ref{tab:cross-method-10models}). Crucially, we apply the exact Stage~1 and Stage~2 circuits locked on our synthetic 80-pair development set \textbf{strictly zero-shot}---without viewing any editing method, real entity, or new prompt template. Box~2 contrasts the prompt structures of these two complementary cross-paradigm stress tests.

\begin{figure}[t]
\centering
\includegraphics[width=0.92\textwidth]{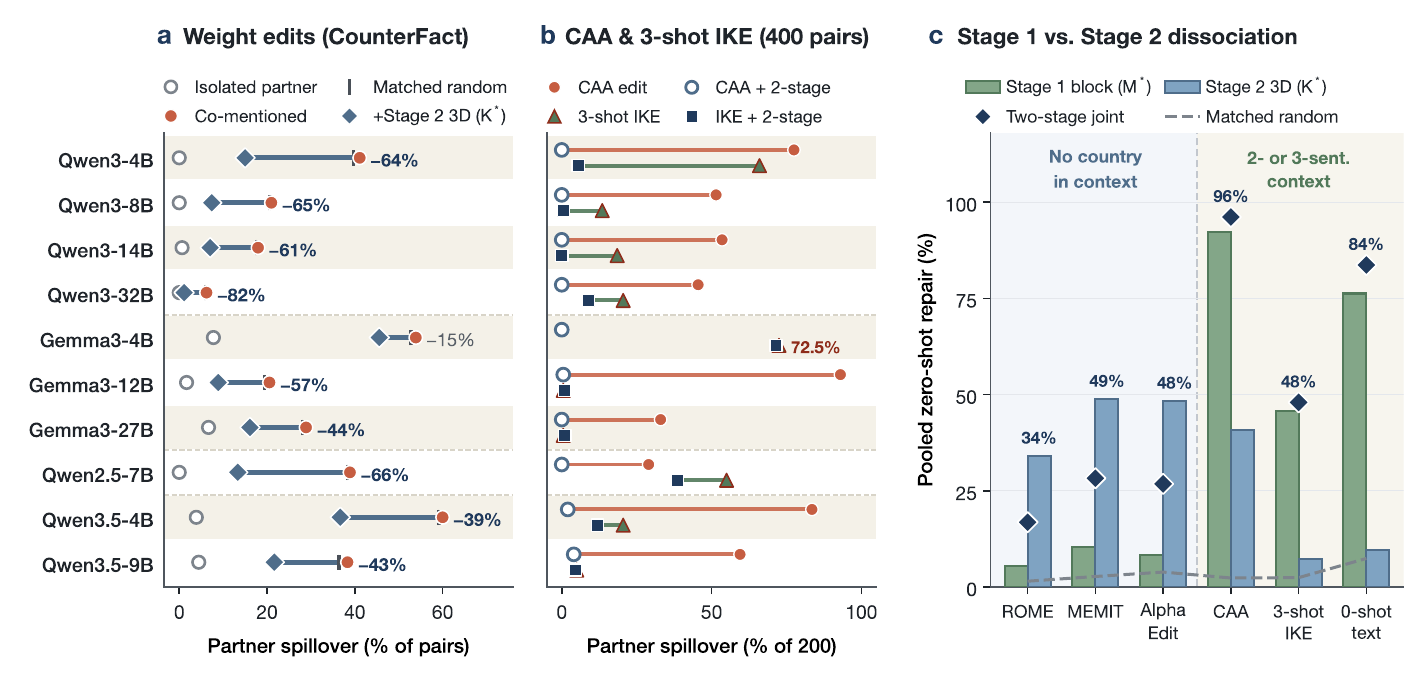}
\caption{\textbf{Cross-paradigm knowledge editing and zero-shot circuit transfer across all ten models.} \textbf{(a)} Zero-entity-reuse \texttt{CounterFact} weight edits ($585$ same-country pairs $\times 3$ methods $= 1{,}755$ edits, averaged across \texttt{ROME}, \texttt{MEMIT}, and \texttt{AlphaEdit}): isolated partner memory rarely spills over (open circles), co-mention without any country words triggers $6\%\text{--}60\%$ spillover (terracotta), and zero-shot \textbf{Stage~2 3D Query Steering} (slate-blue diamonds) reduces spillover by $39\%\text{--}82\%$ in nine models with $0/1{,}755$ source losses (gray ticks = matched random circuits). \textbf{(b)} Held-out 400-pair \texttt{Edit-1st} spillover before vs.\ after zero-shot two-stage repair under \texttt{CAA} ($1{,}053{:}41$) and 3-shot \texttt{IKE} ($545{:}53$, pushing sub-threshold \texttt{Gemma3-4B-IT} to $145/200 = 72.5\%$). \textbf{(c)} Pooled ten-model \textbf{double dissociation} across all six editing methods: \textbf{Stage~2 3D Query Steering} dominates when no country word appears in context (\emph{left}), whereas position-invariant \textbf{Stage~1 Pointer Blocking} and two-stage circuits dominate when two-sentence context is steered or a third sentence shifts slot geometry (\emph{right}).}
\label{fig:exp7}
\end{figure}

\begin{promptbox}[Box 2: Prompt Structures for Real-Entity Weight Edits vs.\ 3-Shot IKE]
\small
\textbf{Track 1 --- Real-entity co-mention (no country words in context; \texttt{ROME}/\texttt{MEMIT}/\texttt{AlphaEdit}):}\\
\texttt{Fact: \{Real Person A\} is a notable figure. \{Real Person B\} is a notable figure. The capital of \{Real Person B\}'s country is}\\[5pt]
\textbf{Track 2 --- Canonical 3-shot \texttt{IKE} (appends a third \texttt{New Fact:} sentence shifting slot geometry):}\\
\texttt{[3 in-context demonstrations: UPDATE + RETAIN + COPY]}\\
\texttt{Fact: Amanda Cunningham is from Russia. Ivy Knight is from Russia.}\\
\texttt{New Fact: Amanda Cunningham is from France. The capital of Ivy Knight's country is}
\end{promptbox}

\subsection{Track 1: Real-Entity Parametric Weight Editing (\texttt{ROME}, \texttt{MEMIT}, \texttt{AlphaEdit})}

From Wikidata-resolved \texttt{CounterFact} citizenship (\texttt{P27}) records \citep{meng2022locating,petroni-etal-2019-language}, we qualify each model's unedited parametric recall and partition real individuals with \textbf{strict zero entity reuse} into $52\text{--}60$ same-country pairs ($585$ total across ten models) and $25\text{--}30$ disjoint different-country pairs ($290$ total; $166\text{--}196$ unique entities per model). Using Wikitext-103 non-centered MLP covariance ($65{,}536$ tokens) at early-mid layers strictly below $L_{\mathrm{write}}$, we apply three generations of closed-form MLP weight editors and verify bitwise weight restoration after all $2{,}625$ edits (implementation details in Appendix~\ref{app:scope}):
\begin{itemize}[leftmargin=1.5em,itemsep=2pt]
    \item \textbf{\texttt{ROME}} \citep{meng2022locating}: Rank-1 update to a single early-mid MLP down-projection layer.
    \item \textbf{\texttt{MEMIT}} \citep{meng2023memit}: Multi-layer update distributing the residual shift evenly across five consecutive MLP layers.
    \item \textbf{\texttt{AlphaEdit}} \citep{fang2025alphaedit}: Null-space-projected multi-layer update constraining $\Delta W$ to preserve existing factual keys with minimal collateral interference on unrelated stored factual associations across the model.
\end{itemize}

Across all ten models, Person~A edit efficacy reaches $98.3\%\text{--}100.0\%$ ($78.8\%\text{--}99.2\%$ paraphrase accuracy; $70.8\%\text{--}95.2\%$ neighborhood invariance in $29/30$ cells). When querying Person~B \emph{in isolation}, parametric spillover is rare: only $1.9\%\text{--}3.8\%$ of pairs ($0\%$ in $15/30$ model--method cells), confirming that none of the three weight editors corrupted B's stored parameters.

Yet \textbf{co-mentioning both real people with no country words at all} (Box~2) induces substantial \texttt{Edit-1st} spillover across all three editors: \textbf{202/585 ($34.5\%$)} for \texttt{ROME}, \textbf{184/585 ($31.5\%$)} for \texttt{MEMIT}, and \textbf{194/585 ($33.2\%$)} for \texttt{AlphaEdit} ($6\%\text{--}60\%$ per model; Figure~\ref{fig:exp7}a). Crucially, running the identical co-mention evaluation on the $290$ disjoint \emph{different-country} pairs shows that while generic co-mention interference exists---mainly in compact 4B models---it is less than half as frequent: \textbf{44/290 ($15.2\%$)} for \texttt{ROME}, \textbf{38/290 ($13.1\%$)} for \texttt{MEMIT}, and \textbf{45/290 ($15.5\%$)} for \texttt{AlphaEdit} (preserving $97.9\%\text{--}98.6\%$ source efficacy and $79.0\%\text{--}80.7\%$ partner accuracy), confirming that shared prior citizenship amplifies co-mention spillover by \textbf{$2.1\times\text{--}2.4\times$} (two-sided Fisher exact $p \le 2.1\times 10^{-8}$ across all three editors). Because the weight update alters Person~A's parametric recall below $L_{\mathrm{write}}$ with no literal country token in context, spillover also occurs under \texttt{Edit-2nd} order, though with a clear \texttt{Edit-1st} bias ($184{:}128$ for \texttt{MEMIT} and $194{:}136$ for \texttt{AlphaEdit}, exact sign $p \le 6.1\times 10^{-8}$).\footnote{When literal prior countries are explicitly stated in the prompt (\texttt{conflict}), modern models follow the literal text on $50\%\text{--}80\%$ of pairs; among pairs where the weight edit overrides the text, zero-shot Stage~2 3D Query Steering still repairs $67\%\text{--}100\%$ of spillovers in \texttt{Qwen3-32B} with $0$ source losses (Appendix~\ref{app:scope}).}

Applying our frozen \textbf{Stage~2 3D Query Steering} zero-shot cuts \texttt{Edit-1st} co-mention spillover across all $1{,}755$ same-country edits by \textbf{$+272/{-}0$ net spillover drops} ($202 \to 127$ for \texttt{ROME}, $184 \to 87$ for \texttt{MEMIT}, and $194 \to 94$ for \texttt{AlphaEdit}; a $37.1\%$, $52.7\%$, and $51.5\%$ reduction in spillover counts, corresponding to $34.2\%$, $48.9\%$, and $48.5\%$ strict recovery of Person~B's original capital---and $52\%\text{--}100\%$ across \texttt{Qwen3}, \texttt{Gemma3-12B}, \texttt{Qwen2.5-7B}, and \texttt{Qwen3.5-9B}) with \textbf{$0 / 1{,}755$ source losses}, versus only $1.5\%\text{--}3.9\%$ for matched random circuits (both-correct $+79/{-}1$, $+109/{-}3$, and $+108/{-}2$; all $p \le 1.3\times 10^{-22}$).

\subsection{Track 2: Activation Steering and In-Context Editing (\texttt{CAA}, 3-Shot \texttt{IKE}, Natural Updates)}

On the 400 unseen test pairs across all ten models ($4{,}000$ pairs per method; Figure~\ref{fig:exp7}b,c), we test three non-parametric regimes:
\begin{enumerate}[leftmargin=1.5em,itemsep=3pt]
    \item \textbf{Contrastive Activation Addition (\texttt{CAA}; \citealp{rimsky-etal-2024-steering}):} Instead of modifying weights, we compute a difference-in-means steering vector $v_{\mathrm{CAA}}$ on the 40-pair calibration set (updated minus original country) and add $+\beta v_{\mathrm{CAA}}$ at Amanda's token during inference. \texttt{CAA} closely mirrors single-layer replacement, producing \textbf{$1{,}094$ same-country spillovers} ($1{,}053{:}41$ \texttt{Edit-1st}:\texttt{Edit-2nd}, $p = 6.3\times 10^{-273}$; only $1/4{,}000$ on distinct-country controls). Frozen two-stage circuits repair \textbf{$1{,}052 / 1{,}094$ ($96.2\%$)} zero-shot versus only $2.3\%$ for norm-matched random circuits ($+1{,}375/{-}6$ both-correct, $p < 10^{-300}$).
    \item \textbf{Canonical 3-shot \texttt{IKE} \citep{zheng-etal-2023-can}:} Without touching weights or activations, \texttt{IKE} prepends three demonstrations (\texttt{UPDATE}, \texttt{RETAIN}, \texttt{COPY}) and appends \texttt{New Fact: Amanda is from France.} (Box~2). Despite $99.9\%$ efficacy on Amanda and an explicit \texttt{RETAIN} example, 3-shot \texttt{IKE} triggers \textbf{$545{:}53$} \texttt{Edit-1st}:\texttt{Edit-2nd} spillovers ($p = 5.0\times 10^{-143}$), pushing sub-threshold \texttt{Gemma3-4B-IT} to \textbf{$145{:}19$} ($p = 2.4\times 10^{-38}$) and confirming our \S\ref{sec:stage1} diagnosis.
    \item \textbf{0-shot natural-language updates:} Appending a plain natural-language update without few-shot templates yields fewer spillovers (\textbf{$133{:}2$}, $p = 7.4\times 10^{-40}$), mostly in compact 4B--9B and hybrid models while 12B--32B Transformers resist ($0\text{--}2$ cases); frozen two-stage circuits repair \textbf{$83.7\%$ ($113/135$)} of all spillovers strictly zero-shot.
\end{enumerate}

\subsection{Why Stage~1 and Stage~2 Succeed in Opposite Regimes (Double Dissociation)}

Comparing Track~1 and Track~2 reveals a classic \textbf{double dissociation}: the two circuit stages repair \emph{opposite} failure regimes, proving they are separate physical mechanisms rather than redundant copies (Figure~\ref{fig:exp7}c):
\begin{itemize}[leftmargin=1.5em,itemsep=1pt,topsep=2pt]
    \item \textbf{When no country word appears in context (\texttt{ROME}, \texttt{MEMIT}, \texttt{AlphaEdit}):} Because the two-sentence prompt has no repeated country tokens to deduplicate, Stage~1 Pointer Blocking has minimal effect ($5\%\text{--}10\%$), whereas \textbf{Stage~2 3D Query Steering dominates} ($34\%\text{--}49\%$ strict recovery; $37\%\text{--}53\%$ spillover drop) because the two-sentence slot geometry stays intact.
    \item \textbf{When a third sentence shifts slot geometry (3-shot \texttt{IKE}):} Appending \texttt{New Fact:} shifts the prompt from two sentences to three, causing fixed two-sentence Stage~2 3D Query Steering to drop to \textbf{$7.2\%$} alone. Conversely, \textbf{position-invariant Stage~1 Pointer Blocking} (and two-stage circuits) take over, rescuing \textbf{$89.6\%\text{--}100.0\%$} across \texttt{Qwen3-4B/8B/14B}, $49.1\%$ in \texttt{Qwen3-32B}, and $63.4\%$ in \texttt{Qwen3.5-4B} (pooled $48.0\%$, $287/598$, $+308/{-}23$ both-correct, $p = 7.9\times 10^{-65}$).
    \item \textbf{When two-sentence shared context is steered (\texttt{CAA}):} Both stages align cleanly, yielding $96.2\%$ zero-shot repair.
\end{itemize}

\clearpage
\section{Discussion, Related Work, and Limitations}
\label{sec:discussion}

\begin{takeawaybox}[Synthesis: Shared-Source Pointer Retrieval]
Across ten models, four architecture families, and seven update regimes ($99/99$ active primary tests passing pooled Holm correction at $p_{\mathrm{Holm}} \le 2.44\times 10^{-4}$; Appendix Figure~\ref{fig:holm-matrix}), spillover reduces to \textbf{Shared-Source Pointer Retrieval}:
\begin{enumerate}[leftmargin=1.4em,itemsep=1pt,topsep=2pt]
    \item \textbf{Stage 1 (\textcircled{1} Early Pointer Heads):} Causal masking lets only the later entity attend to a matching predecessor, writing an erasable \texttt{same/shared} pointer (\S\ref{sec:stage1}) while local memory stays $97.8\%$ intact (\S\ref{sec:stage2-probes}); \textbf{Stage~1 Pointer Blocking} rescues $96.4\%$.
    \item \textbf{Stage 2 (\textcircled{3} Late Readout Heads):} Sparse late softmax ensembles ($8\text{--}20$ heads, $<0.8\%$, \S\ref{sec:localization}) read a 3D positional subspace to gate first-hop broadcast (\S\ref{sec:stage2-probes}--\S\ref{sec:stage2-routing}); \textbf{Stage~2 3D Query Steering} repairs up to $100\%$, and both stages dissociate across real edits (\S\ref{sec:editing}).
\end{enumerate}
\end{takeawaybox}

\vspace{-4pt}
\subsection{Related Work}

\paragraph{Entity binding and state tracking.}
Classic binding theory and connectionist accounts formalize how attributes bind to entities \citep{treisman1980integration,smolensky1990binding}. Recent mechanistic work characterizes binding IDs, relational cells, linear decoding, and dynamic rebinding for \emph{distinct} entity--attribute pairs or updates to a \emph{single} entity \citep{kim2023tracking,feng2024binding,prakash2024tracking,hernandez2024relations,dai-etal-2026-cell,oh-demberg-2026-retrieval,gurarieh2026mixing}. We show what happens when two entities share the \emph{same} fact: models perform implicit deduplication during encoding, coupling entities via a shared-source pointer that turns single-entity updates into cross-entity spillover.

\paragraph{Circuit discovery and workspace lenses.}
Our pipeline builds on Transformer circuit analysis and causal abstraction \citep{elhage2021framework,olsson2022induction,wang2022ioi,geiger2021causal,geiger2024alignments,conmy2023circuits,wu2024pyvene}, moving beyond observational attention \citep{jain2019attention,wiegreffe2019attention,brunner2020identifiability} via \texttt{EAP-IG} discovery paired with exact forward verification \citep{syed2024attribution,hanna2024faith}. Using \texttt{JacobianLens} \citep{gurnee2026verbalizable} and tuned-lens ideas \citep{belrose2023eliciting}, we separate intact local memory from global workspace broadcast competition.

\paragraph{Knowledge editing, activation steering, and cognitive swaps.}
MLP factual recall work \citep{geva2021memories,geva2022predictions,geva-etal-2023-dissecting} motivated parametric editors \citep{decao2021editing,mitchell2022mend,mitchell2022serac,meng2022locating,meng2023memit,fang2025alphaedit}, in-context editing \citep{zheng-etal-2023-can}, and activation steering \citep{turner2023steering,todd2024functions,rimsky-etal-2024-steering}, alongside studies of ripple effects and update failures \citep{hase2023localization,zhong2023mquake,cohen-etal-2024-evaluating,guo2026contextchangesunderstandingupdate}. Even null-space-constrained \texttt{AlphaEdit} suffers context-triggered spillover when co-mentioned entities share a prior fact---mirroring feature-swap errors in human and primate working memory \citep{bays2009precision,fallon2018updating,mcmaster2022swaps,alleman2024swaps}---and frozen two-stage circuits restore independent readout without retraining.

\vspace{-4pt}
\subsection{Limitations and Ethical Considerations}

\paragraph{Limitations.}
First, our synthetic suite tests two-hop $\text{country}\to\text{capital}$ prompts and our real-entity suite tests Wikidata citizenship (\texttt{P27}) pairs; extending zero-shot transfer to multi-relation dialogues remains future work. Second, transfer has clear structural boundaries: fixed 3D steering vectors index two-sentence slot geometry, so appending a third \texttt{New Fact:} sentence in 3-shot \texttt{IKE} requires slot re-indexing ($7.2\%$ repair alone); similarly, in \texttt{Gemma3-4B-IT} ($M^*{=}1$ locked on zero-spillover dev data) and natural updates in \texttt{Gemma3-12B}/\texttt{Qwen3.5-9B}, Stage~1 Pointer Blocking only partially suppresses spillover or trims update adherence ($22\text{--}41/400$ source losses). Third, in Track~1, although shared citizenship more than doubles spillover over the $290$ different-country pairs ($2.1\times\text{--}2.4\times$), generic co-mention interference ($13.1\%\text{--}15.5\%$) and \texttt{Edit-2nd} spillover ($184{:}128$, $194{:}136$) also occur, and evaluating Stage~2 steering on different-country co-mentions remains open. Finally, \texttt{Qwen2.5-7B} shows minor two-stage side effects ($1\text{--}2$ damaged distinct-country pairs), and scaling our \texttt{bfloat16} pipeline and linear \texttt{JacobianLens} ($n=120$ Wikitext-103 passages for \texttt{Qwen3.5-9B}) to 70B+ models remains open.

\vspace{-4pt}
\paragraph{Ethical considerations.}
Synthetic cohorts use fictional names without targeting real individuals. Real-entity editing (\S\ref{sec:editing}, Appendix~\ref{app:scope}) uses public \texttt{CounterFact} citizenship records \citep{meng2022locating} linked to \texttt{LAMA} Wikidata IDs \citep{petroni-etal-2019-language} strictly as transient in-memory probes, restoring weights bitwise after every pair ($2{,}625/2{,}625$ verified) to support safer knowledge editing.

\clearpage
\section*{References}
\renewcommand{\refname}{}
\vspace{-2.0em}
\begin{multicols}{2}
\bibliographystyle{acl_natbib}
\bibliography{references}
\end{multicols}

\vspace{0.8em}
\noindent{\color{CardBorder}\rule{\textwidth}{0.8pt}}
\vspace{0.4em}
\appendix
\setcounter{figure}{0}
\renewcommand{\thefigure}{S\arabic{figure}}
\setcounter{table}{0}
\renewcommand{\thetable}{A\arabic{table}}

\section{Experimental Protocol and Zero-Leakage Cohort Audit}
\label{app:methods}\label{app:example}

\paragraph{Cohort construction and zero-leakage verification.}
For full audit traceability against our released scripts, the three disjoint cohorts discussed in \S\ref{sec:spillover} correspond to internal identifiers \texttt{CAL40} (calibration set, $n=40$), \texttt{LOC80} (development set, $n=80$), and \texttt{CONF400} (held-out test set, $n=400$). Both the 80-pair development set and the 400-pair held-out test set balance 10 country-update transitions, 2 sentence templates, and 2 edit orders (\texttt{Edit-1st} vs.\ \texttt{Edit-2nd}, logged as \texttt{A}-first/\texttt{B}-first in released scripts), with $2$ replicates per cell in the development set and $10$ replicates per cell in the test set. Automated \texttt{cohort\_audit.json} checks verified strictly zero overlap in group IDs and full person names between the 400-pair test set (800 unique names) and the calibration set, the development set, the 20-group four-person positional basis set, and the 80-group normal contrast bank. Greedy decoding uses a 12-token budget in native \texttt{bfloat16} with no quantization or CPU weight offloading; multi-GPU models (\texttt{Qwen3-32B}, \texttt{Gemma3-27B-IT}) partition transformer blocks evenly across two 48\,GiB GPUs with verified zero-op and self-patch numerical error equal to $0.0$.

\paragraph{Concrete behavior on held-out test item \#0006 (Amanda Cunningham \& Ivy Knight).}
On item \texttt{extension\_v1/E03/\allowbreak confirm400\_identity\_v2/0006} (Box~1) in \texttt{Qwen3-32B}, the unedited shared-country prompt outputs \textbf{Moscow} / \textbf{Moscow}. Replacing Amanda's ``Russia'' at calibrated layer \texttt{L45} with ``France'' from the distinct-country donor prompt outputs \textbf{Paris} / \textbf{Paris} (strict spillover). Single-head 3D query steering ($K=1$) fails to repair it (\textbf{Paris} / \textbf{Paris}), whereas either Stage~1 Pointer Blocking ($M^*{=}20$) or Stage~2 3D Query Steering (Top-16) cleanly restores \textbf{Paris} / \textbf{Moscow}.

\section{\texorpdfstring{\texttt{JacobianLens}}{JacobianLens} Spectrum, Head Homology, and Full Control Tables}
\label{app:jlens}

\begin{figure}[!htbp]
\centering
\includegraphics[width=0.65\textwidth]{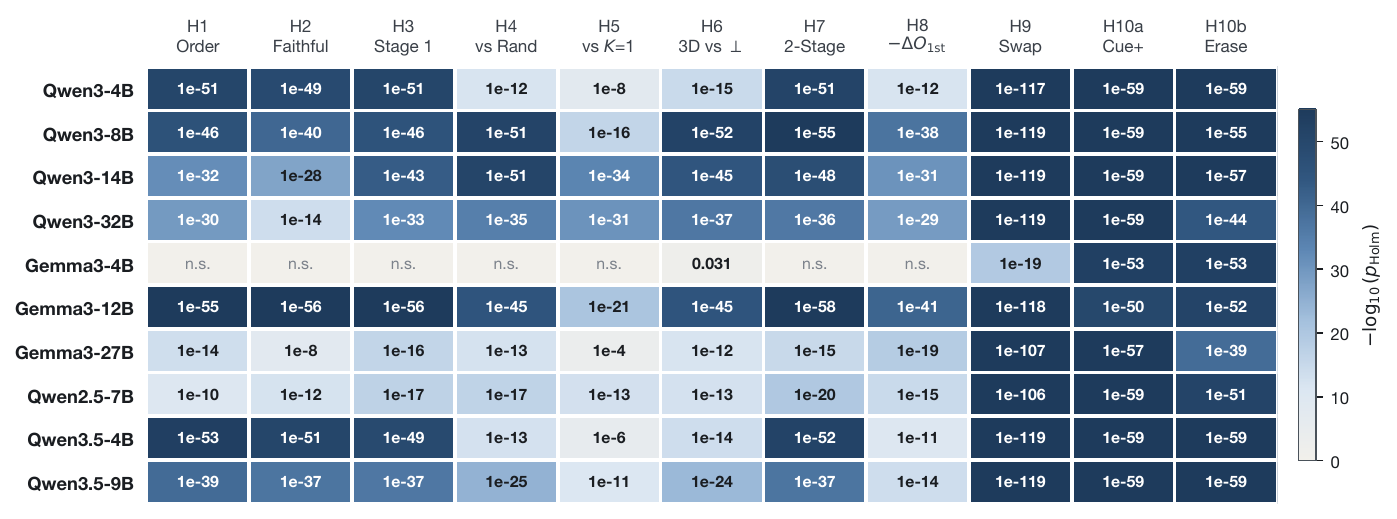}
\caption{\textbf{Exact Holm-Bonferroni significance matrix across all 10 models $\times$ 11 pre-registered primary hypothesis tests (400-pair test set).} Entries report model-wise 11-way Holm-adjusted two-sided exact paired sign-test $p$-values ($\text{n.s.} = p \ge 0.05$). Across the nine spillover-active models, all $99/99$ tests also pass 99-way pooled Holm-Bonferroni correction at $p_{\mathrm{Holm,pooled\text{-}99}} \le 2.44\times 10^{-4}$.}
\label{fig:holm-matrix}
\end{figure}

\paragraph{Lens provenance and statistical testing.}
Nine models use pre-fitted Wikitext-103 \citep{merity2017pointer} \texttt{JacobianLens} checkpoints matching the exact evaluated weights. For \texttt{Qwen3.5-9B}, all 31 source-layer Jacobians ($4096\times 4096$) were fitted natively via official \texttt{jlens.fitting.fit} and \texttt{JacobianLens.merge} across 120 passages ($\ge 600$ characters, \texttt{max\_seq\_len=128}, \texttt{skip\_first=16}) from \texttt{wikitext-103-raw-v1} without borrowing base-model weights. All 11 pre-registered primary hypothesis tests per model (\texttt{H1}--\texttt{H10b}; Figure~\ref{fig:holm-matrix}) use paired two-sided exact binomial sign tests alongside 100,000-iteration sign-flip permutation tests and 10,000-resample bootstrap 95\% confidence intervals ($99/99$ tests across the nine active models pass 99-way pooled Holm--Bonferroni correction \citep{holm1979simple} at $p \le 2.44\times 10^{-4}$; $103/110$ pass 110-way pooled Holm at $p < 0.05$).

\begin{table}[t]
\caption{\textbf{Full structural controls, distinct-country specificity, and circuit-level output decomposition across all nine spillover-active models (400-pair held-out test set).} \emph{Orth.\ repair} projects $q_1 - q_0$ onto the $(d_{\mathrm{head}}-3)$-dimensional orthogonal remainder $(I - \Pi)$; \emph{Rand.\ repair} applies the fixed 3D steering vectors to $K^*$ norm-matched random heads in the same layers; \emph{Distinct ctrl} tests Stage~2 3D Query Steering on edited distinct-country controls (newly damaged pairs in parentheses). Output decomposition columns correspond to \S\ref{sec:stage2-routing} and report strict spillover repair counts relative to full Stage~2 steering ($100\%$ benchmark): removing Amanda suppression (\texttt{Full}$\to$\texttt{-1st}), adding only Amanda suppression (\texttt{+1st only}), or adding only Ivy boosting (\texttt{+2nd only}).}
\label{tab:controls-decomposition}
\centering\footnotesize
\renewcommand{\arraystretch}{0.90}
\setlength{\tabcolsep}{4.5pt}
\begin{tabular}{@{}lccccccccc@{}}
\toprule
\headrow
Model & Edited & 3D $K^*$ & Per-case & Orth.\ & Rand.\ & Distinct & \multicolumn{3}{c}{Output decomposition ($/ \text{spill}$)} \\
\cmidrule(lr){8-10}
\headrow
 & ($/400$) & ($/400$, dmg) & 3D repair & repair & repair & ctrl & \texttt{Full}$\to$\texttt{-1st} & \texttt{+1st only} & \texttt{+2nd only} \\
\midrule
Qwen3-4B & 225/400 & \textbf{278/400} (2) & 52/171 & 4/171 & 1/171 & 397/400 (0) & 51 $\to$ 6 & \textbf{47} & 6 \\
Qwen3-8B & 214/400 & \textbf{383/400} (0) & 139/156 & 13/156 & 1/156 & 400/400 (0) & 139 $\to$ 19 & \textbf{132} & 23 \\
Qwen3-14B & 225/400 & \textbf{381/400} (0) & 94/110 & 8/110 & 2/110 & 400/400 (0) & 94 $\to$ 8 & \textbf{89} & 11 \\
Qwen3-32B & 272/400 & \textbf{391/400} (0) & 94/100 & 9/100 & 2/100 & 400/400 (0) & 94 $\to$ 6 & \textbf{88} & 3 \\
Gemma3-12B-IT & 201/400 & \textbf{359/400} (0) & 152/191 & 12/191 & 4/191 & 400/400 (0) & 153 $\to$ 16 & \textbf{124} & 13 \\
Gemma3-27B-IT & 347/400 & \textbf{391/400} (1) & 43/48 & 9/48 & 1/48 & 400/400 (0) & 43 $\to$ 1 & \textbf{46} & 1 \\
Qwen2.5-7B & 295/400 & \textbf{368/400} (1) & 62/63 & 13/63 & 2/63 & 380/400 (1) & 61 $\to$ 17 & \textbf{63} & 14 \\
Qwen3.5-4B & 220/400 & \textbf{266/400} (1) & 50/180 & 2/180 & 0/180 & 400/400 (0) & 51 $\to$ 10 & \textbf{39} & 13 \\
Qwen3.5-9B & 266/400 & \textbf{333/400} (0) & 70/134 & 5/134 & 0/134 & 400/400 (0) & 70 $\to$ 23 & \textbf{46} & 20 \\
\bottomrule
\end{tabular}
\end{table}

\begin{table}[!htbp]
\caption{\textbf{\texttt{JacobianLens} workspace dimensionality, zero-shot probes, and relation cue readout across all ten models (400-pair test set).} $r_{90}$ counts singular vectors capturing $90\%$ of $\|J_\ell\|_F^2$ at $L_{\mathrm{write}}$; $L_{\mathrm{rel}} > L_{\mathrm{write}}$ is each model's dev-locked peak relation-readout layer (\S\ref{sec:stage1}). Zero-shot probes trained on distinct-country dev prompts are evaluated at $\ell = L{-}2$, confirming $97.8\%$ ($1{,}128/1{,}153$; $0\%$ flipped to Amanda's new country in six of nine active models) retention of Ivy's own country at her token.}
\label{tab:jlens-workspace}
\centering\footnotesize
\renewcommand{\arraystretch}{0.90}
\setlength{\tabcolsep}{4pt}
\resizebox{\textwidth}{!}{%
\begin{tabular}{@{}lccccccc@{}}
\toprule
\headrow
Model & $r_{90}$ ($L_{\mathrm{write}}$) & Ivy token $P_J$ ($L{-}2$) & Question $P_J$ & $L_{\mathrm{rel}}$ & Same$-$Diff & Block drop & Top-25 literal \\
\headrow
 & ($\% d_{\mathrm{model}}$) & Ivy-own : Amanda-new & peak Amanda-new & & J-logit ($+$:$-$) & J-logit ($+$:$-$) & Same / Diff $\to$ Blk \\
\midrule
Qwen3-4B & 398 (15.6\%) & 89.5\% : 9.9\% ($171$) & 100.0\% & L22 & $+11.76$ (200:0) & $-9.19$ (200:0) & L22: 7.0/0 $\to$ 0.0\% \\
Qwen3-8B & 733 (17.9\%) & 96.8\% : 3.2\% ($156$) & 93.6\% & L22 & $+15.81$ (200:0) & $-5.24$ (198:2) & L20: 13.5/0 $\to$ 0.0\% \\
Qwen3-14B & 653 (12.8\%) & \textbf{100\% : 0\%} ($110$) & 91.8\% & L22 & $+7.73$ (200:0) & $-5.35$ (199:1) & L22: 0.0/0 $\to$ 0.0\% \\
Qwen3-32B & 811 (15.8\%) & \textbf{99.0\% : 0\%} ($100$) & 81.0\% & L48 & $+5.88$ (200:0) & $-3.34$ (191:9) & L48: 2.0/0 $\to$ 0.0\% \\
Gemma3-4B-IT & 82 (3.2\%) & 100\% ($0$ spill) & --- & L24 & $+9.48$ (197:3) & $-3.16$ (197:3) & L14: 0.0/0 $\to$ 0.0\% \\
Gemma3-12B-IT & 110 (2.9\%) & \textbf{100\% : 0\%} ($191$) & 99.5\% & L24 & $+6.60$ (195:5) & $-3.94$ (196:4) & L24: 26.5/0 $\to$ 0.0\% \\
Gemma3-27B-IT & 109 (2.0\%) & \textbf{100\% : 0\%} ($48$) & 70.8\% & L36 & $+24.88$ (199:1) & $-10.75$ (187:13) & L28: 5.0/0 $\to$ 0.0\% \\
Qwen2.5-7B & 588 (16.4\%) & \textbf{100\% : 0\%} ($63$) & 57.1\% & L18 & $+5.53$ (200:0) & $-2.43$ (196:4) & L18: 1.0/0 $\to$ 0.0\% \\
Qwen3.5-4B & 277 (10.8\%) & 99.4\% : 0.6\% ($180$) & 98.9\% & L18 & $+3.93$ (200:0) & $-2.23$ (200:0) & L14: 0.0/0 $\to$ 0.0\% \\
Qwen3.5-9B & 529 (12.9\%) & \textbf{100\% : 0\%} ($134$) & 96.3\% & L14 & $+7.26$ (200:0) & $-3.56$ (200:0) & L15: 99.5/0 $\to$ 8.5\% \\
\bottomrule
\end{tabular}%
}
\end{table}

\begin{figure}[!htbp]
\centering
\includegraphics[width=0.80\textwidth]{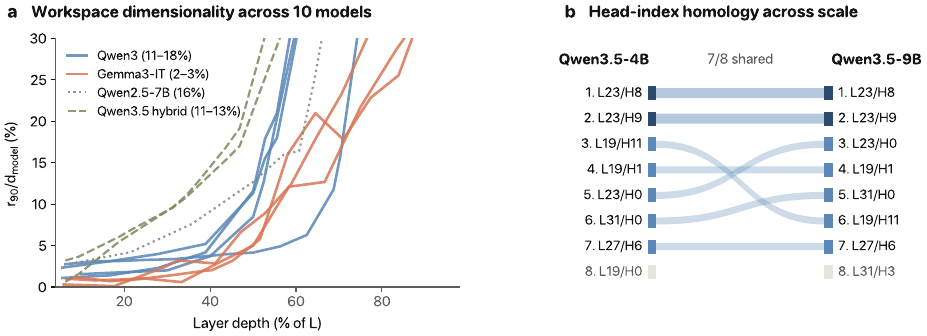}
\caption{\textbf{Workspace dimensionality compression and cross-scale hybrid head homology.} \textbf{(a)} Fraction of $d_{\mathrm{model}}$ required to capture $90\%$ of $\|J_\ell\|_F^2$ across normalized model depth in all ten models. \textbf{(b)} Independent \texttt{EAP-IG} Late Readout Head rankings in \texttt{Qwen3.5-4B} ($d=2560$) and \texttt{Qwen3.5-9B} ($d=4096$) share $7/8$ of their Top-8 heads, led identically by \texttt{L23/H8} and \texttt{L23/H9}.}
\label{fig:svd-homology}
\end{figure}

\section{Pre-Update Sensitivity and Full 10-Model Cross-Paradigm Editing Audit}
\label{app:preupdate}\label{app:scope}

\paragraph{Pre-update shared-source sensitivity.}
Independent cohorts prior to our ten-model sweep established that Person~B's answer already depends on Person~A's matching sentence before any edit occurs: (1) in unedited three-person prompts (same-country A, target B, different-country D across all six orders, $n=400$), replacing A's attention values shifts B's capital log-probability by $1.208$ versus $0.107$ (replacing D) in \texttt{Qwen3.5-4B} and by $6.584$ versus $0.102$ in \texttt{Gemma3-12B}; and (2) masking direct attention from the question to B's own sentence across both sentence orders still leaves B's capital correct in $213/400$ (\texttt{Qwen3-4B}) and $176/400$ (\texttt{Gemma3-12B}) same-country prompts, compared to just $5/400$ when A has a different country (extended to all ten models on the $200$ \texttt{Edit-1st} test pairs in Appendix~\ref{app:closure}, Table~\ref{tab:mechanistic-closure}). Five-layer block replacements on \texttt{Qwen3-4B}, \texttt{Qwen3.5-4B}, and \texttt{Gemma3-12B} likewise produced strictly \texttt{Edit-1st} spillovers ($102$, $179$, and $187/400$ pairs, respectively).

\paragraph{Cross-paradigm implementation details and full 10-model audit.}
Table~\ref{tab:cross-method-10models} audits all ten models across all six editing methods from \S\ref{sec:editing}. For \texttt{ROME}, \texttt{MEMIT}, and \texttt{AlphaEdit}, non-centered MLP second-moment matrices $C_0 = \mathbb{E}[k k^\top]$ are estimated over $65{,}536$ Wikitext-103 \citep{merity2017pointer} tokens at early-mid layers below $L_{\mathrm{write}}$ (\texttt{L5}/\texttt{L4}--\texttt{8} for 4B--9B \texttt{Qwen}, \texttt{L6}/\texttt{L4}--\texttt{8} for \texttt{Qwen3-14B}, \texttt{L10}/\texttt{L8}--\texttt{12} for \texttt{Qwen3-32B}, \texttt{L5}/\texttt{L3}--\texttt{7} for \texttt{Gemma3-4B}, \texttt{L7}/\texttt{L6}--\texttt{10} for \texttt{Gemma3-12B}, \texttt{L9}/\texttt{L7}--\texttt{11} for \texttt{Gemma3-27B}), using \texttt{float64} Woodbury solves ($6.2\times 10^{-6}$ to $1.3\times 10^{-3}$ relative error) and median-anchored null-space projectors ($42.5\%\text{--}60.3\%$ rank). On post-FFN-RMSNorm \texttt{Gemma3} models, multi-layer pre-norm \texttt{mlp.down\_proj} targets are optimized directly through \texttt{post\_feedforward\_layernorm} to avoid sphere saturation. Under literal-country conflict (\texttt{Fact: \{A\} has a citizenship from \{old\}.}), models follow literal text on $50\%\text{--}80\%$ of pairs ($11\text{--}29/60$ updated); on updated pairs in \texttt{Qwen3-32B}, zero-shot Stage~2 3D Query Steering repairs $2/3$, $3/3$, and $3/4$ spillovers with $0$ source losses.

\begin{table}[!htbp]
\caption{\textbf{Full 10-model cross-paradigm editing and zero-shot circuit transfer audit (\S\ref{sec:editing}).} \emph{Track 1} evaluates real-person \texttt{CounterFact} (\texttt{P27}) pairs with strict zero entity reuse ($N_{\mathrm{same}}$ pairs/model; \texttt{QIDs} = unique Wikidata entity IDs): counts show \texttt{Edit-1st} co-mention spillover before $\to$ after zero-shot Stage~2 3D Query Steering (all with $0$ source losses; pooled spillover drops are $37.1\%$, $52.7\%$, and $51.5\%$), while percentages in parentheses report strict recovery of Person~B's original capital (pooled $34\%$, $49\%$, and $48\%$). \emph{Track 2} evaluates the 400-pair held-out test set per model (\texttt{Edit-1st}:\texttt{Edit-2nd} spillovers under editing alone $\to$ zero-shot two-stage repair).}
\label{tab:cross-method-10models}
\centering\footnotesize
\renewcommand{\arraystretch}{0.85}
\setlength{\tabcolsep}{4.5pt}
\resizebox{\textwidth}{!}{%
\begin{tabular}{@{}lccccccc@{}}
\toprule
\headrow
Model & $N_{\mathrm{same}}$ & \multicolumn{3}{c}{Track 1: \texttt{CounterFact} co-mention ($\text{Edit}\to\text{Stage~2 3D }K^*$)} & \multicolumn{3}{c}{Track 2: 400-pair test set ($\text{1st:2nd spill}\to\text{2-Stage rep.}$)} \\
\cmidrule(lr){3-5}\cmidrule(lr){6-8}
\headrow
 & (QIDs) & \texttt{ROME} & \texttt{MEMIT} & \texttt{AlphaEdit} & \texttt{CAA} steering & 3-shot \texttt{IKE} & 0-shot text \\
\midrule
Qwen3-4B & 60 (196) & $27\to\mathbf{16}$ (41\%) & $24\to\mathbf{5}$ (71\%) & $23\to\mathbf{6}$ (74\%) & $155{:}1 \to \mathbf{155/156}$ & $132{:}2 \to \mathbf{120/134}$ & $52{:}0 \to \mathbf{50/52}$ \\
Qwen3-8B & 54 (174) & $10\to\mathbf{1}$ (80\%) & $11\to\mathbf{5}$ (55\%) & $13\to\mathbf{6}$ (54\%) & $103{:}0 \to \mathbf{103/103}$ & $27{:}0 \to \mathbf{26/27}$ & $4{:}0 \to \mathbf{4/4}$ \\
Qwen3-14B & 52 (166) & $9\to\mathbf{4}$ (56\%) & $9\to\mathbf{3}$ (67\%) & $10\to\mathbf{4}$ (60\%) & $107{:}19 \to \mathbf{113/126}$ & $37{:}0 \to \mathbf{37/37}$ & $0{:}0 \to \text{---}$ \\
Qwen3-32B & 59 (192) & $2\to\mathbf{0}$ (100\%) & $5\to\mathbf{1}$ (80\%) & $4\to\mathbf{1}$ (75\%) & $91{:}0 \to \mathbf{89/91}$ & $41{:}14 \to \mathbf{27/55}$ & $2{:}0 \to \mathbf{2/2}$ \\
\midrule
Gemma3-4B-IT & 60 (196) & $36\to\mathbf{32}$ (11\%) & $30\to\mathbf{25}$ (13\%) & $31\to\mathbf{25}$ (13\%) & $1{:}0 \to \mathbf{1/1}$ & $145{:}19 \to 5/164$ & $25{:}0 \to \mathbf{21/25}$ \\
Gemma3-12B-IT & 60 (196) & $9\to\mathbf{5}$ (33\%) & $14\to\mathbf{5}$ (64\%) & $14\to\mathbf{6}$ (57\%) & $186{:}3 \to \mathbf{183/189}$ & $1{:}0 \to \mathbf{1/1}$ & $0{:}0 \to \text{---}$ \\
Gemma3-27B-IT & 60 (196) & $15\to\mathbf{9}$ (40\%) & $19\to\mathbf{10}$ (37\%) & $18\to\mathbf{10}$ (39\%) & $66{:}1 \to \mathbf{66/67}$ & $1{:}2 \to \mathbf{2/3}$ & $1{:}0 \to \mathbf{1/1}$ \\
\midrule
Qwen2.5-7B & 60 (194) & $23\to\mathbf{9}$ (57\%) & $23\to\mathbf{7}$ (61\%) & $24\to\mathbf{8}$ (54\%) & $58{:}17 \to \mathbf{69/75}$ & $110{:}15 \to \mathbf{42/125}$ & $0{:}0 \to \text{---}$ \\
\midrule
Qwen3.5-4B & 60 (196) & $44\to\mathbf{32}$ (20\%) & $28\to\mathbf{16}$ (43\%) & $36\to\mathbf{18}$ (50\%) & $167{:}0 \to \mathbf{162/167}$ & $41{:}0 \to \mathbf{24/41}$ & $30{:}0 \to \mathbf{21/30}$ \\
Qwen3.5-9B & 60 (196) & $27\to\mathbf{19}$ (30\%) & $21\to\mathbf{10}$ (52\%) & $21\to\mathbf{10}$ (52\%) & $119{:}0 \to \mathbf{111/119}$ & $10{:}1 \to 3/11$ & $19{:}2 \to \mathbf{14/21}$ \\
\midrule
\textbf{Pooled (10)} & \textbf{585} & $202\to\mathbf{127}$ (34\%) & $184\to\mathbf{87}$ (49\%) & $194\to\mathbf{94}$ (48\%) & $1053{:}41\to\mathbf{1052/1094}$ & $545{:}53\to\mathbf{287/598}$ & $133{:}2\to\mathbf{113/135}$ \\
\bottomrule
\end{tabular}%
}
\end{table}

\clearpage
\section{Stage 2 Hard Blocking, Late Ivy Readout Control, and Attention-Shift Audit}
\label{app:closure}

Using strictly frozen dev circuits ($L_{\mathrm{write}}$, Top-$K^*$, and layer-matched random $K^*$ heads from \texttt{seed=0}), Table~\ref{tab:mechanistic-closure} reports four full ten-model controls closing our mechanistic account:
\begin{enumerate}[leftmargin=1.4em,itemsep=1pt,topsep=2pt]
    \item \textbf{Stage~2 hard blocking vs.\ mask-free 3D steering (400-pair test set):} Conditionally masking the non-queried sentence at ``\texttt{is}'' ($> L_{\mathrm{write}}$) on only the $<0.8\%$ Top-$K^*$ heads repairs \textbf{$100.0\%$ ($668/668$)} across all six standard 7B--32B models and \textbf{$88.1\%$ ($1{,}016/1{,}153$)} pooled ($0$ source loss; $2/4{,}000$ distinct damage), outperforming masking \emph{all} late softmax heads ($86.4\%$, $15$ distinct damage) vs.\ \textbf{$0.78\%$ ($9/1{,}153$)} on random $K^*$ heads (all nine $p \le 1.7\times 10^{-18}$). On hybrid \texttt{Qwen3.5}, even all-late blocking hits a $50.6\%\text{--}57.5\%$ ceiling ($57.8\%\text{--}61.9\%$ Top-$K^*$), confirming linear-state mixing (\S\ref{sec:stage2-routing}). Unconditional Sentence~1 blocking ruins \texttt{Ask-1st} ($0\%\text{--}7.5\%$ in five models; $1{,}644/2{,}000 = 82.2\%$ source losses; $2{,}247/4{,}000$ distinct damages), underscoring mask-free 3D steering ($87.1\%$ on 7B--32B, $0$ source loss in $8/10$ models, bidirectional swaps).
    \item \textbf{\textcircled{4} Late Ivy Readout Control ($\text{Ivy}\to\text{``is''}$, $> L_{\mathrm{write}}$, 80-pair dev set):} Under the same \textbf{Edited Same}$-$\textbf{Unedited Same} 5-point \texttt{EAP-IG} contrast as \textcircled{3}, $\text{Ivy}\to\text{``is''}$ averages \textbf{$+2.05\%$} of each model's total four-site attribution $Z_m$ ($4.8\%$ of \textcircled{3}), dropping across \texttt{Qwen3-4B} $\to$ \texttt{32B} ($+8.1\% \to -1.8\%$, mirroring Table~\ref{tab:jlens-workspace}'s $9.9\% \to 0\%$ probe leak) and turning negative in \texttt{Gemma3-12B} ($-3.6\%$; neg.\ $-1.23$ vs.\ pos.\ $+0.49$, protective heads defending Moscow).
    \item \textbf{Top-$K^*$ attention-weight shift (400-pair test set, \texttt{Ask-2nd}, $n{=}200$):} Before any edit, sharing a country jumps ``\texttt{is}'' attention onto Amanda by \textbf{$3.45\times$} ($6.2\% \to 21.4\%$, $2.3\times\text{--}6.4\times$, all $10/10$ $p \le 8.1\times 10^{-42}$) while draining Ivy ($36.4\% \to 26.2\%$); mask-free $+v_{\mathrm{fixed},k}^{(c)}$ halves Amanda attention (\textbf{$-49.4\%$}, $22.0\% \to 11.1\%$, $200/200$ in all $10/10$ models, $p = 1.2\times 10^{-60}$) and restores Ivy ($29.1\% \to 34.2\%$).
    \item \textbf{10-model unedited $\text{Ivy}\to\text{``is''}$ direct-masking diagnostic (400-pair test set, $n{=}200$):} Scaling Appendix~\ref{app:preupdate} to all ten models, masking direct ``\texttt{is}'' $\to$ Ivy attention leaves \textbf{Unedited Same} prompts \textbf{$99.7\%$ ($1{,}993/2{,}000$)} correct vs.\ \textbf{$34.4\%$ ($688/2{,}000$)} on \textbf{Distinct} ($9/10$ models $p \le 2.8\times 10^{-14}$; $99.5\%\text{--}100\%$ vs.\ $0\%\text{--}1.5\%$ in \texttt{Qwen3-4B/8B/14B} and \texttt{Gemma3-12B}). Only 62-layer \texttt{Gemma3-27B} preserves $199/200$ on Distinct via indirect relay through intermediate question tokens prior to ``\texttt{is}''.
\end{enumerate}

\begin{table}[!htbp]
\caption{\textbf{Full 10-model mechanistic closure controls (\S\ref{sec:localization}, \S\ref{sec:stage2-routing}, Appendix~\ref{app:closure}).} \emph{Stage~2 Hard Block} compares mask-free \texttt{3D $K^*$} against conditional Top-$K^*$ (\texttt{Cond.\ $K^*$}), all-late (\texttt{All}), random $K^*$ (\texttt{Rand}), and unconditional Sentence~1 (\texttt{Uncond.\ S1} \texttt{Edit-1st} source loss $/200$). \emph{\textcircled{4} $\text{Ivy}\to\text{``is''}$} reports after-edit \texttt{EAP-IG} share of total four-site attribution $Z_m$ (vs.\ \textcircled{3} $52\%$). \emph{Top-$K^*$ $w(\text{``is''},\text{Sent.\ 1})$} reports mean attention on $200$ \texttt{Ask-2nd} pairs for Unedited Distinct $\to$ Unedited Same (all $10/10$ $p \le 8.1\times 10^{-42}$) and Edited Same $\to$ 3D (all $10/10$ $p = 1.2\times 10^{-60}$). \emph{Uned.\ Blk.\ S2} reports accuracy ($/200$) masking direct ``\texttt{is}'' $\to$ Ivy on Unedited Same vs.\ Distinct.}
\label{tab:mechanistic-closure}
\centering\footnotesize
\renewcommand{\arraystretch}{0.83}
\setlength{\tabcolsep}{3.6pt}
\resizebox{\textwidth}{!}{%
\begin{tabular}{@{}lccccccccc@{}}
\toprule
\headrow
Model & \multicolumn{4}{c}{Stage~2 Hard Block repair ($\%$, 400-pair test)} & Uncond.\ S1 & \textcircled{4} $\text{Ivy}\to\text{``is''}$ & \multicolumn{2}{c}{Top-$K^*$ $w(\text{``is''}, \text{Sent.\ 1})$ ($\%$)} & Uned.\ Blk.\ S2 \\
\cmidrule(lr){2-5}\cmidrule(lr){8-9}
\headrow
 & 3D $K^*$ & Cond.\ $K^*$ & All late & Rand $K^*$ & src.\ loss & $\% Z_m$ (pos/neg) & Dist.\ $\to$ Same & Edit $\to$ 3D & Same / Dist. \\
\midrule
Qwen3-4B & 31\% & \textbf{94\%} & 94\% & 0.6\% & 182/200 & $+8.1\%$ ($+3.2/-0.5$) & $3.4 \to \mathbf{15.8}$ & $16.4 \to \mathbf{8.3}$ & \textbf{199} / 3 \\
Qwen3-8B & 89\% & \textbf{100\%} & 100\% & 0.0\% & 200/200 & $+3.7\%$ ($+1.9/-0.4$) & $4.6 \to \mathbf{16.6}$ & $17.6 \to \mathbf{9.2}$ & \textbf{200} / 0 \\
Qwen3-14B & 85\% & \textbf{100\%} & 100\% & 5.5\% & 173/200 & $+1.2\%$ ($+0.8/-0.6$) & $5.1 \to \mathbf{15.1}$ & $16.3 \to \mathbf{8.8}$ & \textbf{200} / 0 \\
Qwen3-32B & 93\% & \textbf{100\%} & 100\% & 0.0\% & 184/200 & $\mathbf{-1.8\%}$ ($+0.3/-0.6$) & $4.0 \to \mathbf{25.7}$ & $28.1 \to \mathbf{12.0}$ & \textbf{200} / 28 \\
\midrule
Gemma3-4B-IT & --- & --- & --- & --- & 162/200 & $\mathbf{-8.3\%}$ ($+0.4/-1.0$) & $8.4 \to \mathbf{19.7}$ & $21.3 \to \mathbf{10.5}$ & \textbf{199} / 98 \\
Gemma3-12B-IT & 79\% & \textbf{100\%} & 100\% & 1.0\% & 200/200 & $\mathbf{-3.6\%}$ ($+0.5/-1.2$) & $5.4 \to \mathbf{14.8}$ & $15.5 \to \mathbf{9.5}$ & \textbf{199} / 3 \\
Gemma3-27B-IT & 90\% & \textbf{100\%} & 100\% & 0.0\% & 157/200 & $+2.2\%$ ($+1.1/-0.7$) & $5.0 \to \mathbf{23.1}$ & $22.8 \to \mathbf{13.4}$ & 199 / 199 \\
\midrule
Qwen2.5-7B & 100\% & \textbf{100\%} & 100\% & 0.0\% & 192/200 & $+4.8\%$ ($+0.9/-0.2$) & $5.3 \to \mathbf{16.1}$ & $16.8 \to \mathbf{10.2}$ & \textbf{197} / 67 \\
\midrule
Qwen3.5-4B & 26\% & \textbf{58\%} & 51\% & 0.0\% & 84/200 & $+5.8\%$ ($+0.5/-0.1$) & $8.4 \to \mathbf{33.8}$ & $32.1 \to \mathbf{14.2}$ & \textbf{200} / 136 \\
Qwen3.5-9B & 50\% & \textbf{62\%} & 57\% & 0.0\% & 110/200 & $+8.3\%$ ($+0.5/-0.1$) & $12.7 \to \mathbf{33.9}$ & $32.9 \to \mathbf{15.3}$ & \textbf{200} / 154 \\
\midrule
\textbf{Pooled / Mean} & \textbf{65.0\%} & \textbf{88.1\%} & \textbf{86.4\%} & \textbf{0.78\%} & \textbf{1644/2000} & \textbf{$+2.05\%$} & $\mathbf{6.2 \to 21.4}$ & $\mathbf{22.0 \to 11.1}$ & \textbf{1993 / 688} \\
\bottomrule
\end{tabular}%
}
\end{table}

\end{document}